\documentclass[10pt,journal,compsoc]{IEEEtran}
\usepackage{amsmath}
\usepackage{hyperref}
\usepackage{amssymb}
\usepackage{graphicx}
\usepackage{subfigure}
\usepackage{amsfonts}
\usepackage{amsbsy}

\usepackage{epsfig}
\usepackage{booktabs}

\usepackage{times}
\usepackage{graphicx}

\usepackage{algorithm}
\usepackage{algorithmic}
\usepackage{graphicx}
\usepackage{cases}
\usepackage{multirow}
\usepackage{epsfig}
\usepackage{epstopdf}

\usepackage{booktabs}
\usepackage{subfigure}
\usepackage{cases}
\usepackage{enumerate}
\usepackage{wrapfig}
\usepackage{picinpar}

\usepackage{cite}
\usepackage{bm}
\usepackage{boxedminipage}
\usepackage{amsfonts}
\usepackage{multirow}
\usepackage{color}
\usepackage{array}

\usepackage[normalem]{ulem}
\useunder{\uline}{\ul}{}

\newcommand{\Rmnum}[1]{\uppercase\expandafter{\romannumeral #1\relax}}

\usepackage{caption}

\usepackage{amsmath}

\usepackage{algorithmic}

\usepackage{array}

\begin{document}
\title{ComAgent3D: An Agentic System for Point Cloud Completion in the Wild}

\author{ Rui Chen,
        Zhe Zhu,
        An Li, Piaopiao Yu, 
        Song Wang,~\IEEEmembership{Senior Member,~IEEE}, and
        Mingqiang Wei,~\IEEEmembership{Senior Member,~IEEE}
        \IEEEcompsocitemizethanks{
            \IEEEcompsocthanksitem R. Chen, Z. Zhu, and M. Wei are with the School of Computer Science and Technology, Nanjing University of Aeronautics and Astronautics, Nanjing, China (e-mail: chenrui@nuaa.edu.cn; zhuzhe0619@nuaa.edu.cn; mingqiang.wei@gmail.com).
            \IEEEcompsocthanksitem A. Li is with EngineAI Robotics Technology Co., Ltd., Shenzhen, China (e-mail: lia@engineai.com.cn).
            \IEEEcompsocthanksitem P. Yu is with the School of Artificial Intelligence, Nanjing University of Aeronautics and Astronautics, Nanjing, China (e-mail: yupiaopiao@nuaa.edu.cn).
            \IEEEcompsocthanksitem S. Wang is with the School of Computer Science and Control Engineering, Shenzhen University of Advanced Technology, Shenzhen, China (e-mail: wangsong@suat-sz.edu.cn).
            \IEEEcompsocthanksitem R. Chen and Z. Zhu contributed equally to this work.
        }%

}

\IEEEtitleabstractindextext{%
\begin{abstract}
Point cloud completion aims to recover complete object geometry from partial observations, yet reliable completion of real-world scans remains challenging.
Existing methods rely on learned mappings or predefined reconstruction pipelines, without explicitly reasoning about the observed object's structure to determine how it should be completed.
We introduce ComAgent3D, an agentic system for zero-shot point cloud completion that uses a multimodal large language model (MLLM) to interpret partial observations, direct reconstruction tools, and iteratively verify and correct the resulting shapes.
ComAgent3D translates its understanding of partial observations into completion instructions and coordinates image completion and image-to-3D generation to infer complete object structures.
The completed image supports both structural verification and global shape alignment with the input in pose and scale.
To recover instance-specific geometry, a refinement agent distinguishes shape errors from missing observations and selects geometric corrections that fit observed surfaces while preserving plausible unobserved structures.
Feedback from intermediate results allows the agents to revise generation instructions and correction decisions.
We further extend the system to single-image scene reconstruction.
Extensive experiments demonstrate that ComAgent3D substantially outperforms existing methods on real-world point cloud completion benchmarks and achieves state-of-the-art performance in both tasks.
Our code is available at \url{https://github.com/Tumb1eweed/ComAgent3d}.
\end{abstract}

}

\maketitle
\IEEEdisplaynontitleabstractindextext
\IEEEpeerreviewmaketitle
\label{sec:intro}
\section{Introduction}
Point clouds provide a direct geometric representation of the physical world and underpin applications ranging from robotics and autonomous driving to mixed reality and scene understanding. In practice, however, self-occlusion, limited viewpoints, and sensor resolution often leave the captured point clouds incomplete~\cite{realpc}. Such incompleteness can impair object understanding and the performance of downstream tasks. Recovering complete geometry from such partial evidence is therefore a fundamental problem in 3D vision~\cite{Pcn,Pointr}.

\begin{figure*}[!t]
    \centering
    \includegraphics[width=0.95\textwidth]{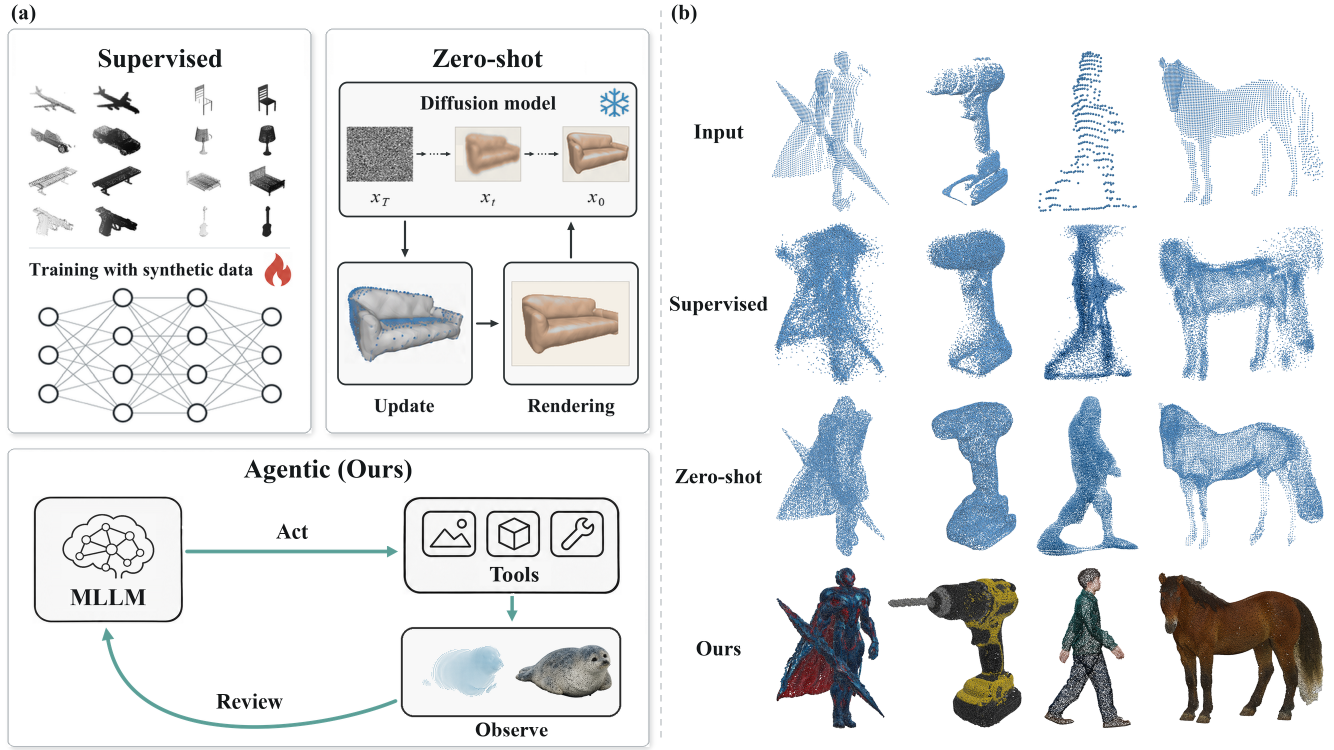}
    \color{black}
    \caption{The difference between existing methods and ours.
    (a) Existing paradigms rely on either supervised networks trained on paired
    synthetic data~\cite{Pcn} or fixed zero-shot pipelines guided by pretrained
    diffusion models~\cite{sds-complete}. In contrast, ComAgent3D adopts an
    agentic paradigm that uses an MLLM to reason and invoke generative models
    and geometric tools within a closed loop.
    (b) Qualitative results across four challenging objects, comparing
    representative supervised~\cite{AdaPoinTr} and zero-shot~\cite{compc}
    baselines with ComAgent3D. Our method recovers faithful structure and fine
    geometric details even under severe sparsity and novel categories.}
    \label{fig:completion_paradigms}
\end{figure*}

Supervised completion methods learn mappings from partial to complete geometry using paired training data~\cite{Pcn,Snowflakenet,AdaPoinTr,PointSea}. Their performance on real scans drops sharply when object structures or missing patterns differ from those seen during training~\cite{realpc}. More recently, zero-shot approaches~\cite{sds-complete,compc,Yan_2026_CVPR} draw on the broader shape knowledge of generative models, improving robustness on real-world scans and alleviating these generalization limitations. Nevertheless, completion quality on challenging real-world scans remains far from satisfactory. Existing approaches employ generative models within predefined pipelines, without explicit reasoning about the input object's structure. We argue that such structural understanding is crucial for deciding how to use these models to reconstruct the observed object.

Recent agentic systems use large language models and their multimodal counterparts as reasoning cores that interpret tasks, direct specialized tools, and evaluate their outputs. Such systems have demonstrated their capabilities in software engineering, exemplified by OpenAI Codex~\cite{codexagent} and Claude Code~\cite{claudecode}, as well as in scientific research~\cite{lu2026aiscientist,gottweis2026coscientist} and robotic manipulation~\cite{saycan,geminirobotics15}. These advances motivate us to place multimodal reasoning at the core of point cloud completion, enabling agents to make reconstruction decisions based on their understanding of the observed object.

We introduce \textbf{ComAgent3D} (Fig.~\ref{fig:completion_paradigms}(a)), an agentic system for zero-shot point cloud completion, with a multimodal large language model (MLLM) as its reasoning and decision-making core. ComAgent3D autonomously interprets the structure revealed by partial observations, uses this understanding to decide how to recover a complete shape with generative tools, and iteratively verifies and corrects the reconstruction. The system couples two complementary capabilities: mining prior knowledge to infer complete structure, and adapting the inferred shape to the observed instance. Figure~\ref{fig:completion_paradigms}(b) illustrates the resulting completions across different object structures.

Generative foundation models have shown strong capabilities in synthesizing images and 3D shapes~\cite{stablediffusion,trellis}. To draw on these capabilities, we propose a \emph{Prior Mining Agent} that translates its understanding of the partial observation into explicit completion instructions. Guided by these instructions, an image generation model produces a complete object image from the input's depth projection. This image allows the agent to assess the inferred structure and revise its instructions when needed, before passing the accepted result to an image-to-3D model to obtain a complete shape.

The generated shape is expressed in the normalized coordinate system of the 3D generative model and may also differ from the scanned instance in local geometry. We therefore adapt it to the input through global alignment and local geometric refinement. Our \emph{Global Shape Alignment} module uses the completed image to bridge the generator and input coordinate systems. The image retains the projected locations of the observed parts, allowing its estimated geometry to be anchored to the original scan through these locations. We then align the generated shape with this geometric reference to place it in the input coordinate frame. Even after alignment, part proportions and local surfaces may still differ from the observation. A mismatch with the partial scan can reflect a genuine shape error or simply missing observations. Our \emph{Geometric Refinement Agent} makes this distinction using the MLLM's understanding of object structure, directing geometric tools to correct supported discrepancies while preserving plausible unobserved geometry. Feedback from the updated shape then guides subsequent correction decisions.

We evaluate ComAgent3D on real-world point clouds from Redwood, ScanNet, Waymo, and KITTI, covering both indoor RGB-D scans and sparse outdoor LiDAR observations. We further extend the framework to single-image scene reconstruction and assess its performance on 3D-FRONT and HouseCat6D. Quantitative and qualitative comparisons demonstrate improved geometric fidelity over existing methods in both object completion and scene reconstruction.

Our main contributions are summarized as follows:
\begin{itemize}
    \item We propose \textbf{ComAgent3D}, a novel agentic system for zero-shot point cloud completion in the wild.
    \item We introduce a Prior Mining Agent that uses an MLLM to interpret partial observations and invoke generative foundation models to infer complete object structure.
    \item We develop Global Shape Alignment by linking the partial observation and inferred shape through their shared image reference, reducing the alignment ambiguity caused by missing geometry and instance differences.
    \item We introduce a Geometric Refinement Agent to fit the aligned shape to the observed instance, using an MLLM to guide geometric corrections based on observed discrepancies and feedback from prior updates.
    \item Extensive experiments on multiple real-world completion benchmarks demonstrate that ComAgent3D outperforms existing methods by a large margin. Our framework also extends object-level completion to single-image scene reconstruction of every object instance in the image.
\end{itemize}

A preliminary version of this work was presented at \textit{CVPR 2025} as GenPC~\cite{genpc}. This paper extends the conference version in three aspects:
\begin{itemize}
    \item \textbf{Framework redesign.} GenPC follows predefined generation and refinement strategies, with no explicit reasoning mechanism to diagnose intermediate failures and reconsider how completion should proceed. Consequently, errors can propagate across stages. In this version, we transform GenPC into an agentic system, where an MLLM serves as the reasoning core to interpret partial observations and autonomously direct generation and geometric refinement based on feedback from intermediate results.
    \item \textbf{Technical advances.} Guided by this agentic perspective, we substantially redesign the core technical components of GenPC. These advances strengthen prior mining through explicit understanding of the observed structure and enable more targeted geometric adaptation of inferred shapes to the observed instance.
    \item \textbf{Extended evaluation.} We further extend the method to scene reconstruction and significantly expand the experimental evaluation across multiple benchmarks.
\end{itemize}

\label{sec:related}
\section{Related Work}

\subsection{Point Cloud Completion}
Early learning-based methods represent shapes with voxels or implicit grids and infer the missing geometry using 3D convolutional networks~\cite{3depn,han2017high,varley2017shape,xie2020grnet}. Point-based networks avoid cubic memory growth and directly predict complete point sets. PCN~\cite{Pcn} introduced a coarse-to-fine point generation architecture, followed by folding-, tree-, and displacement-based decoders~\cite{liu2020morphing,pf-net,wang2020cascaded,sa-net,wen2021pmp}. Transformer models further improve long-range structure modeling, including PoinTr~\cite{Pointr}, SnowflakeNet~\cite{Snowflakenet}, SeedFormer~\cite{zhou2022seedformer}, SVDFormer~\cite{SVDFormer}, AdaPoinTr~\cite{AdaPoinTr}, and PointSea~\cite{PointSea}. Image- and view-guided methods introduce complementary appearance or projection cues~\cite{xmfnet,zhu2023csdn,egiinet,vapcnet,pcdreamer,gapm}. These methods achieve strong results when training and test data share categories, poses, and missing patterns, but real scans exhibit substantially different sparsity, noise, topology, and occlusion~\cite{realpc}.

Unpaired, self-supervised, and domain-adaptive completion reduces the dependence on paired partial--complete shapes. Representative approaches learn from unpaired sets~\cite{pcl2pcl,c4c,usspa,lee2025unpaired}, reconstruct withheld observations~\cite{ppnetbmvc,p2c,aclspc}, or adapt across acquisition domains~\cite{optde,liu2024cloudmix,he2025pointsfda}. Although such supervision is easier to obtain, these methods still learn a completion prior from a specified source or target distribution.

Zero-shot methods instead reuse pretrained generative priors at test time. SDS-Complete~\cite{sds-complete} optimizes an implicit surface with a text-to-image diffusion prior, while ComPC~\cite{compc} performs diffusion-guided completion from a Gaussian initialization. GenPC~\cite{genpc} takes a different route: it generates an explicit complete 3D prior and aligns the prior with the partial scan. More recently, LaS-Comp~\cite{Yan_2026_CVPR} combines a pretrained 3D foundation model with explicit replacement and implicit alignment for training-free completion. These studies establish the promise of generative priors, but also expose a common difficulty: a plausible generated shape need not agree with the observed instance in camera pose, scale, or local geometry. ComAgent3D addresses this gap by treating the generated shape as a revisable hypothesis and using observation-dependent actions and residual feedback to update it.

\subsection{3D Generative Priors}
Optimization-based text-to-3D methods distill image diffusion models into neural 3D representations~\cite{DreamFusion,magic3d,Fantasia3D,DreamGaussian,gaussiandreamer}. Multi-view diffusion models improve 3D consistency by synthesizing novel views under camera control~\cite{zero123,shi2023zero123++,liu2024syncdreamer,Wonder3D,voleti2024sv3d,li2024era3d}. Large reconstruction models then recover 3D assets from one or several images in a feed-forward manner~\cite{LRM,wang2024crm,tochilkin2024triposr,instantmesh,liu2024meshformer}. In parallel, native 3D generative models learn distributions over compact 3D latents and produce meshes, radiance fields, or Gaussian representations~\cite{shapevecset,wu2024direct3d,clay,trellis,triposg,zhao2025hunyuan3d20}. Pixal3D~\cite{pixal3d} further generates assets in a pixel-aligned frame by explicitly back-projecting image features.

These models are designed primarily for perceptual fidelity and complete asset generation. Their outputs can contain plausible but instance-inaccurate proportions, and are not generally expressed in the metric frame of a partial scan. Consequently, directly replacing missing points with generated geometry is insufficient for point cloud completion. Our work uses such models only to propose complete shape hypotheses; placement and shape correction are governed by the input point cloud.

\subsection{Point Cloud Registration and Shape Adaptation}
Classical registration alternates correspondence estimation and rigid transformation updates, as exemplified by ICP~\cite{icp}. Learning-based methods improve robustness under limited overlap by predicting overlap-aware keypoints or transformation-invariant correspondences, including PREDATOR~\cite{predator}, GeoTransformer~\cite{geotransformer}, and RoITr~\cite{roitr}. Cross-modal registration additionally exploits image evidence; Diff2I2P~\cite{diff2i2p}, for example, establishes differentiable image-to-point correspondences with a diffusion prior. These methods predominantly align two observations of the same underlying surface. Completion is different because a generated complete prior and a partial scan may depict different instances: even a correct global transformation cannot remove local discrepancies in length, thickness, curvature, or articulation.

Geometry processing provides complementary tools for non-rigid alignment. As-rigid-as-possible modeling~\cite{arap} preserves local shape during constrained deformation, while embedded deformation~\cite{embeddeddeformation} represents a smooth warp with a sparse graph of local transformations. Deformation graphs have also been used to track and fuse non-rigid observations~\cite{dynamicfusion}. Their behavior, however, depends critically on reliable constraints; erroneous matches can distort already aligned regions or disconnect articulated structures. ComAgent3D derives deformation constraints from camera-aware multi-view residuals and visible 3D evidence, while regularizing attachments and unsupported regions to retain the completeness of the generated prior.

\subsection{Agentic 3D Generation and Editing}
Large language and multimodal models have recently been used to plan and coordinate 3D content creation. 3D-GPT~\cite{3dgpt} decomposes procedural modeling into task-dispatch, conceptualization, and modeling agents that operate external 3D software. Vinedresser3D~\cite{vinedresser3d} uses a multimodal agent to interpret an editing request, identify the target region and edit type, select an informative view, and invoke image and 3D editing tools. These systems focus on translating user instructions into 3D content operations. ComAgent3D instead addresses an inverse geometric task: its decisions are conditioned on an incomplete observation and intermediate registration residuals. Its agents select observations and bounded tool actions, while dedicated geometric solvers estimate continuous transformations and deformations.

\subsection{Object-Centric 3D Scene Reconstruction}
Object-centric scene reconstruction commonly decomposes an image into instances and reconstructs each object before scene assembly. Retrieval-based methods align CAD models to image observations~\cite{kuo2020mask2cad,gumeli2022roca,gao2024diffcad}, whereas recent generative approaches synthesize or compose object assets without a fixed CAD database~\cite{zhou2024zeroshot,ardelean2025gen3dsr,midi,han2025reparo,lin2025partcrafter}. ComAgent3D follows the compositional formulation but reuses the same observation-driven object completion procedure to place instance geometry in a shared scene coordinate system.

\label{sec:method}
\section{Method}

\subsection{Overview}
\label{sec:method_overview}

\begin{figure*}[t]
    \centering
    \includegraphics[width=\textwidth]{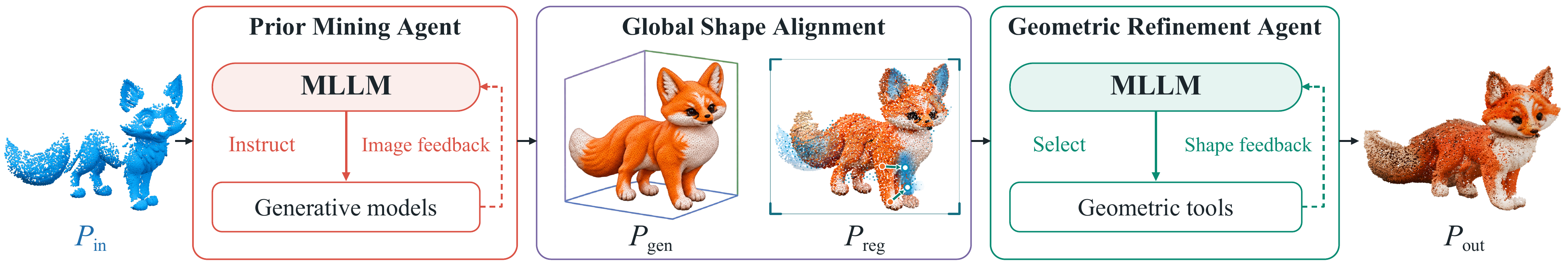}
    \caption{ComAgent3D formulates zero-shot point cloud completion as a
    closed-loop agentic workflow, placing an MLLM at the reasoning core to
    orchestrate generative models and geometric tools under visual feedback.
    Specifically, the Prior Mining Agent directs generative models to infer a
    complete shape $P_{\mathrm{gen}}$ from the partial input $P_{\mathrm{in}}$;
    Global Shape Alignment aligns its pose and scale to the input frame to
    produce $P_{\mathrm{reg}}$; and the Geometric Refinement Agent invokes
    geometric tools to resolve local discrepancies and obtain
    $P_{\mathrm{out}}$ while preserving plausible unobserved geometry. Arrows
    in $P_{\mathrm{reg}}$ highlight local offsets between the aligned prior
    (orange) and input scan (blue), and dashed arrows denote feedback loops for
    revising generation or refinement decisions.}
    \label{fig:compagent_overview}
\end{figure*}

Given a partial point cloud
$P_{\mathrm{in}}=\{p_j\}_{j=1}^{N}\subset\mathbb{R}^3$, our goal is to
recover a complete point cloud $P_{\mathrm{out}}$ that is geometrically
consistent with the input and expressed in the same coordinate frame.
\textcolor{black}{To this end, we introduce ComAgent3D, an agentic system for
point cloud completion (Fig.~\ref{fig:compagent_overview}). The \emph{Prior Mining Agent}
mines prior knowledge from generative foundation models to
infer missing structure and generate a complete 3D shape $P_{\mathrm{gen}}$
from $P_{\mathrm{in}}$. The \emph{Global Shape Alignment} module then aligns
the generated shape with the input in pose and scale, yielding $P_{\mathrm{reg}}$ in the
input coordinate frame for subsequent refinement. The \emph{Geometric
Refinement Agent} further corrects geometric discrepancies between
$P_{\mathrm{reg}}$ and $P_{\mathrm{in}}$ to recover a complete point cloud
consistent with the input geometry.}

\subsection{Prior Mining Agent}
\label{sec:observation_prior}

\begingroup
\color{black}
The Prior Mining Agent (Fig.~\ref{fig:prior_mining}) employs a multimodal large language model
(MLLM) as its decision-making core to guide generative tools in recovering
a complete object from the partial observation. This requires both
plausible missing structure and consistency with the observed geometry.
\textcolor{black}{To meet these requirements, the MLLM interprets the visible parts and their
spatial relationships, using this understanding to select an informative
view and formulate image-completion instructions. After review and any
necessary revision, the agent passes the accepted image to the
image-to-3D tool to obtain $P_{\mathrm{gen}}$.}

\begin{figure}[t]
    \centering
    \includegraphics[width=\columnwidth]{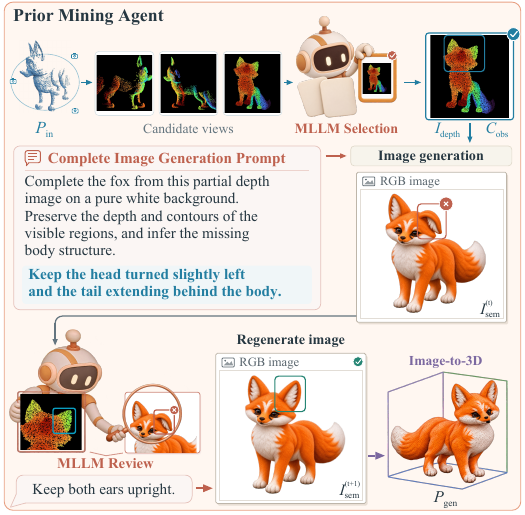}
    \caption{Workflow of the Prior Mining Agent. The MLLM selects an informative
    depth view $I_{\mathrm{depth}}$ and formulates completion instructions.
    During review, it compares the generated image $I_{\mathrm{sem}}^{(t)}$
    against $I_{\mathrm{depth}}$, identifies the folded-ear inconsistency, and
    revises the instructions for regeneration. Only an accepted image
    $I_{\mathrm{sem}}^{(t+1)}$ proceeds to image-to-3D generation to produce
    $P_{\mathrm{gen}}$.}
    \label{fig:prior_mining}
\end{figure}

\noindent\textbf{Informative view selection.}
\textcolor{black}{An informative observation should expose sufficient geometry while making
the visible parts and their spatial relationships easy to interpret.
\textcolor{black}{We sample camera viewpoints on a Fibonacci sphere
centered on the partial bounding box and rank viewpoints by visible point
count.} To avoid
redundant observations, we retain candidates with separated viewing
directions and render their depth images. Geometric visibility alone,
however, does not determine how informative a view is for inferring
missing structure: parts that overlap in one projection may be easier
to distinguish in another. The MLLM therefore compares the candidate images and selects
the view that most clearly reveals the observed parts and their spatial
relationships.}
\textcolor{black}{We retain up to twenty candidates
separated by at least $25^\circ$.}
The selected camera $C_{\mathrm{obs}}$, depth image
$I_{\mathrm{depth}}$, and observed foreground support $\Omega_{\mathrm{obs}}$
provide a fixed reference for \textcolor{black}{each generation-and-review attempt.}

\begin{samepage}
\noindent\textbf{Complete Image Generation.}
\textcolor{black}{With the observation view fixed, the agent uses the object description to
construct a base prompt specifying the task and geometric constraints:}
\begin{quote}
\small
\textcolor{black}{``This is an incomplete scanned depth image of \texttt{\textless object\textgreater}.
Use Image Gen to complete image 1 into an image of the whole
\texttt{\textless object\textgreater}, respecting the depth and contour
constraints of the visible regions in the depth image and using a pure
white background.''}
\end{quote}
\end{samepage}
\textcolor{black}{Here, ``image 1'' refers to $I_{\mathrm{depth}}$. These general instructions
leave the particular arrangement of the observed parts implicit. The
MLLM therefore interprets $I_{\mathrm{depth}}$ to describe the object's
orientation, relative depth order, and connections between visible parts.}
\textcolor{black}{The agent combines this description with the base prompt, making the
observed spatial relationships explicit in the generation instructions.
The enriched prompt and $I_{\mathrm{depth}}$ are supplied together to
the image generation tool to produce a complete RGB image
$I_{\mathrm{sem}}$ while retaining the projected layout of the observed
parts.}

The generated image is reviewed by the MLLM for both observation
consistency and structural plausibility. \textcolor{black}{The agent compares the generated image with the selected depth observation
and their aligned overlay. It checks whether the observed parts retain
their pose, contours, and spatial relationships, while treating unobserved
pixels as regions available for completion. The completed object is also
assessed for coherent part connections and plausible proportions.}
The MLLM returns individual judgments, an acceptance or revision decision,
and a concrete explanation of any discrepancies. \textcolor{black}{When a
candidate fails either criterion, the agent revises the generation
instructions to address the identified problem and generates another
image from the selected depth observation. The new candidate undergoes
the same review; acceptance also requires sufficient coverage of the
observed foreground.}

\noindent\textbf{Image-to-3D generation.}
Once the agent accepts the completed image, it supplies the foreground
to the image-to-3D generation tool, which produces a textured mesh
$\mathcal M$. \textcolor{black}{We uniformly sample points from the generated mesh to obtain the complete
point cloud $P_{\mathrm{gen}}$. The generated shape is expressed in the
generator's coordinate frame, so we next align its pose and scale with
the partial input.}

\par
\endgroup

\subsection{Global Shape Alignment}
\label{sec:global_registration}

\begin{figure*}[t]
    \centering
    \includegraphics[width=\textwidth]{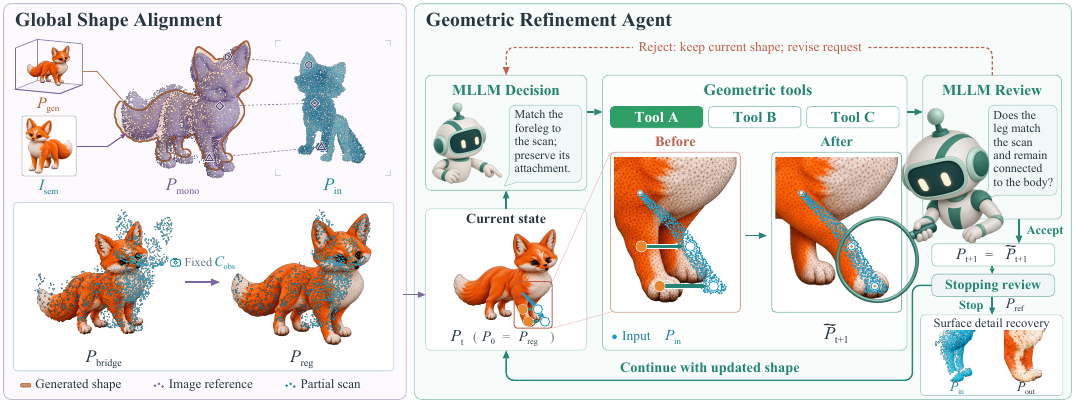}
    \caption{Overview of shape adaptation. \textbf{Left (Global Shape Alignment):}
    $P_{\mathrm{gen}}$ is fitted to the monocular reference $P_{\mathrm{mono}}$
    estimated from $I_{\mathrm{sem}}$, and pixel correspondences (matching
    symbols) anchor it to the input scan $P_{\mathrm{in}}$ to yield
    $P_{\mathrm{bridge}}$; global pose and scale are then refined under the
    fixed view $C_{\mathrm{obs}}$ to obtain $P_{\mathrm{reg}}$. \textbf{Right
    (Geometric Refinement Agent):} Starting from $P_0 = P_{\mathrm{reg}}$, the
    MLLM diagnoses local mismatches and invokes geometric tools (here Tool A for
    part-level foreleg correction) to propose $\widetilde{P}_{t+1}$. Visual
    review either accepts the update as $P_{t+1}$ or rejects it and revises the
    request; once no supported discrepancies remain, stopping review triggers
    surface detail recovery to yield $P_{\mathrm{out}}$.}
    \label{fig:shape_adaptation}
\end{figure*}

\begingroup
\color{black}
This module (Fig.~\ref{fig:shape_adaptation}, left) aligns the generated shape $P_{\mathrm{gen}}$ with the partial
input $P_{\mathrm{in}}$ in pose and scale while preserving its internal
geometry. Direct alignment is difficult because the input covers only
part of the object and may differ locally from the generated instance. We use the
completed image $I_{\mathrm{sem}}$ as a shared reference for transferring
the generated shape into the input coordinate frame. Image-derived
geometry provides an initial alignment, which is then refined against
the observed surface before the Geometric Refinement Agent addresses
local shape discrepancies.

\noindent\textbf{Geometric Reference Construction.}
The completed image retains the projected layout of the observed parts
and conditions generation of the complete shape. It therefore connects
the two sources of geometry through a common image view. A monocular
geometry estimation tool produces a point map $P_{\mathrm{mono}}$ and
camera intrinsics from $I_{\mathrm{sem}}$, associating each valid
foreground pixel with an estimated 3D surface point. This association
provides the image-to-geometry link needed to transfer the reference to
the original observation. We align the generated shape with this
reference using projection and depth agreement in the common image
view, obtaining $T_{\mathrm{gen}\rightarrow\mathrm{mono}}$. All mappings
are proper similarity transforms $T(x)=sRx+t$, with
$R\in\mathrm{SO}(3)$ and $s>0$.

\noindent\textbf{Initial Global Alignment.}
Projection under $C_{\mathrm{obs}}$ associates observed pixels in
$I_{\mathrm{depth}}$ with the original points in $P_{\mathrm{in}}$.
\textcolor{black}{Accounting for image preprocessing, we match these
observed pixels to the corresponding points in $P_{\mathrm{mono}}$.
The image-indexed matches provide candidate 3D pairs.} A robust
similarity fit estimates $T_{\mathrm{mono}\rightarrow\mathrm{in}}$ from
these pairs, anchoring the image-derived geometry to the input pose and
scale. Composing the two mappings transfers this placement to the
complete generated shape:
\begin{equation}
    P_{\mathrm{bridge}}
    = T_{\mathrm{mono}\rightarrow\mathrm{in}}\,
      T_{\mathrm{gen}\rightarrow\mathrm{mono}}(P_{\mathrm{gen}}).
    \label{eq:camera_bridge}
\end{equation}

\noindent\textbf{Alignment Refinement.}
The initialization relies on estimated image geometry. Depth errors and
local differences between this geometry and the generated surface can
leave residual pose and scale errors after the transforms are composed,
even when the point map fits the observed points. We therefore refine
the global transform directly against $P_{\mathrm{in}}$ to correct
these placement errors.

Keeping $C_{\mathrm{obs}}$ fixed, we adjust rotation, translation, and
uniform scale around the initial estimate. For each candidate transform
$T$, we render $T(P_{\mathrm{gen}})$ in this view and evaluate
\begin{align}
 E_{\mathrm{reg}}(T)={}&
 \lambda_{\mathrm{sil}}E_{\mathrm{sil}}(T)
 +\lambda_{\mathrm{depth}}E_{\mathrm{depth}}(T)
 \nonumber\\
 &+\lambda_{\mathrm{surf}}E_{\mathrm{surf}}(T),
 \label{eq:registration_objective}
\end{align}
\textcolor{black}{Here $E_{\mathrm{sil}}$ measures agreement with the
observed foreground, $E_{\mathrm{depth}}$ compares visible depths, and
$E_{\mathrm{surf}}$ measures distances between supported 3D surfaces.
Minimizing $E_{\mathrm{reg}}$ over proper similarity transforms gives
$P_{\mathrm{reg}}=T^*(P_{\mathrm{gen}})$. This corrects the prior's
placement while preserving its
internal geometry.}
\par
\endgroup

\subsection{Geometric Refinement Agent}
\label{sec:partial_transport}

\begingroup
\color{black}
After global alignment, the generated shape may still have
instance-specific errors in part proportions or local surface geometry.
The Geometric Refinement Agent (Fig.~\ref{fig:shape_adaptation}, right) corrects these errors using the partial
observation while preserving unobserved structure. An MLLM inspects
diagnostic evidence, selects and configures a geometric update, and
reviews its effect before accepting it or requesting further correction.
Geometric solvers compute the continuous updates from these requests.

\noindent\textbf{Action Selection.}
\begingroup\color{black}
We initialize the current shape with $P_0=P_{\mathrm{reg}}$ and write
$P_t=\{x_i^t\}$. At each round, the MLLM compares $P_t$ with the
partial observation in six shared views and identifies unresolved part
mismatches and distributed surface residuals. For shape refinement and stopping,
it selects among four actions: \emph{part-level correction} for an
incorrect part pose or proportion, \emph{observed-surface correction}
for small distributed residuals, \emph{transport-guided shape correction}
for broader supported mismatches, and \emph{preserve current shape} when
no supported correction remains. The first three propose a candidate
shape for review; the fourth retains $P_t$. Missing scan regions are
treated as unknown, rather than as evidence against the complete prior.

\noindent\textbf{Part-level correction.}
When a corresponding part has an incorrect pose or proportion, the agent
marks corresponding regions in the prior and observation in two views
and identifies visible source--target surface landmarks. Reprojection
checks test whether these landmarks belong to the selected part
across views. The agent distinguishes pose errors from changes in
intrinsic shape before selecting the local operator. The landmark
positions constrain a local warp
$\Phi_R$ on region $R$:
\begin{equation}
 \begin{aligned}
 \widetilde x_i&=\Phi_R(x_i^t),\\
 \Phi_R(x)&=
 \begin{cases}
  \mathcal T_{w_R(x)}(x),&\text{part motion},\\
  x+w_R(x)d_R(x),&\text{shape correction},
 \end{cases}
 \end{aligned}
 \label{eq:agent_local_action}
\end{equation}
Here $\mathcal T_{w_R}$ interpolates from identity to a fitted part
transform. The full transform has the form
\begin{equation}
 \begin{aligned}
 \mathcal T(x)&=c+Q B(x-c)+t,\\
 B&\in\{I,\,sI,\,I+(s-1)aa^{\mathsf T}\}.
 \end{aligned}
 \label{eq:agent_part_transform}
\end{equation}
where $Q\in\mathrm{SO}(3)$, $s>0$, and $c$ is the transformation center.
The three choices give rigid motion, uniform size adjustment, and
length adjustment along the selected part's principal axis $a$, with
$\|a\|=1$. Axial adjustment preserves transverse dimensions, allowing
an elongated part to change length without changing its thickness.
Pose-only corrections use rigid motion; size or shape changes require
supporting observations. For nonuniform shape errors, $d_R$ is a smooth
field fitted to the landmarks. The weight $w_R$ is one on the selected
part and tapers along surface connections toward zero outside its
support. The attachment may remain fixed or move according to the
observed part relationship.

\begin{figure}[t]
    \centering
    \includegraphics[width=\columnwidth]{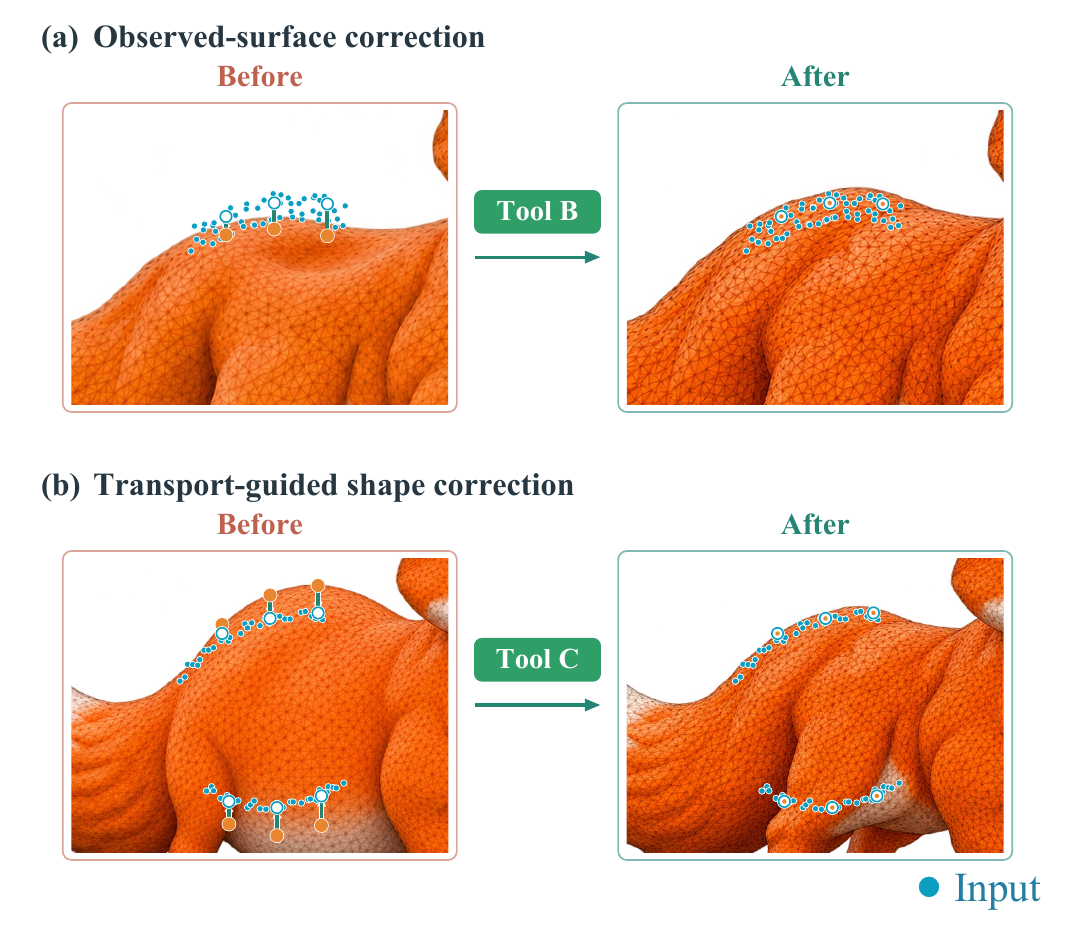}
    \caption{Additional geometric correction actions. (a) Tool B performs
    observed-surface correction, moving a local patch toward the fixed
    cyan scan samples. (b) Tool C performs transport-guided shape correction,
    using separated observed regions to guide a coherent torso update.
    Orange markers and arrows illustrate the proposed surface displacements.}
    \label{fig:refinement_corrections}
\end{figure}

\noindent\textbf{Observed-surface correction.}
When part poses are plausible but small residuals remain across observed
surfaces, the agent requests a narrow observation field. Reliable
multi-view matches $\mathcal A=\{(i,j)\}$ pair current points $x_i^t$
with observed points $p_j$. The field is guided by
\begin{equation}
 \Phi_{\mathrm{obs}}^*=\arg\min_{\Phi}\;
 \sum_{(i,j)\in\mathcal A}w_{ij}\|\Phi(x_i^t)-p_j\|_2^2
 +\lambda E_{\mathrm{smooth}}(\Phi),
 \label{eq:agent_observation_action}
\end{equation}
with $\Phi(x)=x$ away from observed support. Here $w_{ij}$ reflects
match support, and the regularizer keeps nearby points moving
coherently. Thus the action corrects visible surface detail without
pulling unsupported geometry toward scan gaps. Its candidate is
$\widetilde P_{t+1}=\{\Phi_{\mathrm{obs}}^*(x_i^t)\}$, as illustrated in
Fig.~\ref{fig:refinement_corrections}(a).

\noindent\textbf{Transport-guided shape correction.}
For a broader mismatch that cannot be described by a single part or a
narrow surface field, the agent requests a transport-guided correction.
Visibility-aware costs $C$ and relaxed marginals match only supported
portions of the two shapes~\cite{chizat2018uot}:
\begin{align}
 \Pi^*=\arg\min_{\Pi\geq0}\;&
 \langle C,\Pi\rangle-\varepsilon H(\Pi)
 +\tau_p\operatorname{KL}(\Pi\mathbf1\,\|\,a)
 \nonumber\\[-2pt]
 &+\tau_x\operatorname{KL}(\Pi^{\mathsf T}\mathbf1\,\|\,b),
 \label{eq:agent_refinement_transport}
\end{align}
where $a,b$ are sampled masses and $H$ is transport entropy. For a
supported current point, $c_i=\sum_j\Pi^*_{ji}$ measures matching mass
and $\bar p_i=c_i^{-1}\sum_j\Pi^*_{ji}p_j$ is its target. A coarse-to-fine
deformation graph~\cite{embeddeddeformation} propagates these targets:
\begin{equation}
 \Phi_{\mathrm{tr}}^*=\arg\min_{\Phi}\;
 \sum_{i:c_i>0}c_i\|\Phi(x_i^t)-\bar p_i\|_2^2
 +E_{\mathrm{reg}}(\Phi).
 \label{eq:agent_refinement_deformation}
\end{equation}
The regularizer $E_{\mathrm{reg}}$ anchors stable regions and penalizes
distortion and broken attachments~\cite{arap}. The candidate
$\widetilde P_{t+1}=\{\Phi_{\mathrm{tr}}^*(x_i^t)\}$ retains the complete
point set without treating unmatched areas as empty. Figure~\ref{fig:refinement_corrections}(b)
illustrates the resulting broader shape correction.

\noindent\textbf{Preserve current shape.}
If the observed fit is adequate or no supported correction remains
after reviewing the available evidence, the agent requests no change:
\begin{equation}
 \widetilde P_{t+1}=P_t.
 \label{eq:agent_keep_action}
\end{equation}
It records the remaining uncertainty instead of forcing an unsupported
deformation.
\endgroup

\noindent\textbf{Update Verification.}
\textcolor{black}{A geometric proposal first undergoes checks
for agreement with the observed surface and preservation of the
complete shape, considering both the current shape and the initial
aligned shape $P_0$ to assess cumulative change. The MLLM then compares
before-and-after views and local crops to judge whether the targeted
discrepancy was corrected while preserving part connections and
whole-object structure. An accepted candidate becomes
$P_{t+1}=\widetilde P_{t+1}$; if rejected, the current shape is retained
and the identified problem guides the next tool request.}

\textcolor{black}{The agent repeats diagnosis and verification while
supported corrections remain and the round budget permits. A separate
review checks the stopping decision. The last accepted shape is
returned as $P_{\mathrm{ref}}$.}

\noindent\textbf{Surface Detail Recovery.}
Regularized deformation can smooth fine details present in the input.
After the agent stops, deterministic fusion uses multi-view-consistent
correspondences to transfer reliable surface details from
$P_{\mathrm{in}}$ to $P_{\mathrm{ref}}$. The resulting local displacement
field preserves the shape outside the observation band, yielding
$P_{\mathrm{out}}$ with observed details and complete unobserved geometry.
\par
\endgroup

\subsection{Single-Image Scene Reconstruction}
\label{sec:scene_extension}

\begingroup\color{black}
\noindent\textbf{Shared scene observation.}
We extend object completion to a single RGB scene by treating the visible
geometry of each instance as a partial point cloud. Given an image
$I_{\mathrm{scene}}$, a monocular geometry estimator produces a pixel-aligned
3D field $X_{\mathrm{scene}}(u)$ in the scene camera frame. The agent obtains
a mask $\Omega_k$ for each object instance $k$ and selects the corresponding
3D points as its partial cloud $P_{\mathrm{in}}^{(k)}$.
All instance partials are selected from the same estimated scene geometry,
so their observed positions and depth relationships share one camera frame.

\noindent\textbf{Instance-wise reconstruction.}
Each $P_{\mathrm{in}}^{(k)}$ is treated as an object-level partial observation
and follows the three-stage process described above. The Prior Mining Agent
interprets its geometry, selects an informative depth view, and iterates
generation and review to obtain a complete prior $P_{\mathrm{gen}}^{(k)}$.
Global Shape Alignment places this prior in the coordinate frame of
$P_{\mathrm{in}}^{(k)}$, yielding $P_{\mathrm{reg}}^{(k)}$ with the instance's
scene pose and scale. The Geometric Refinement Agent compares the aligned
shape with the observed instance and applies supported local corrections.
Subsequent fusion incorporates observed surface detail to produce the
completed point cloud $P_{\mathrm{out}}^{(k)}$.

\noindent\textbf{Scene assembly.}
Because the instance partials share the scene camera frame, the completed
point clouds retain their relative placement. We combine the completed
instance point clouds to reconstruct the scene.
\endgroup

\label{sec:expe}
\section{Experiment}

\begin{table*}[t]
    \centering
    \caption{Quantitative results on Redwood~\cite{redwood}. CD and EMD are
    scaled by $10^2$, DCD is unscaled, and Comp., Surf., and Detail report
    10-point MLLM visual scores in Astra/Neon order.}
    \label{tab:redwood}
    \small
    \setlength{\tabcolsep}{9pt}
    \begin{tabular}{lccc|ccc}
        \toprule
        \multirow{2}{*}{Method} & \multicolumn{3}{c}{Geometric metrics} & \multicolumn{3}{c}{MLLM scores (Astra/Neon)} \\
        \cmidrule(lr){2-4}\cmidrule(lr){5-7}
        & CD$\downarrow$ & EMD$\downarrow$ & DCD$\downarrow$ & Comp.$\uparrow$ & Surf.$\uparrow$ & Detail$\uparrow$ \\
        \midrule
        PoinTr~\cite{Pointr} & 2.79 & 4.63 & 0.80 & 5.60/4.80 & 3.40/3.80 & 4.30/4.10 \\
        SnowflakeNet~\cite{Snowflakenet} & 2.55 & 4.61 & 0.76 & 6.00/4.90 & 4.00/4.00 & 4.40/4.00 \\
        SVDFormer~\cite{SVDFormer} & 3.57 & 5.42 & 0.84 & 4.80/4.70 & 3.60/3.90 & 4.00/3.90 \\
        AdaPoinTr~\cite{AdaPoinTr} & 3.09 & 4.53 & 0.78 & 5.70/4.90 & 4.20/4.40 & 4.30/4.10 \\
        PCDreamer~\cite{pcdreamer} & 2.71 & 4.01 & 0.74 & 6.10/5.30 & 3.60/4.00 & 4.60/4.60 \\
        ComPC~\cite{compc} & 2.50 & 3.49 & 0.61 & 6.90/6.60 & 5.30/5.30 & 5.80/\textbf{6.30} \\
        GenPC~\cite{genpc} & 1.74 & 2.88 & 0.65 & 6.50/5.80 & 4.50/4.60 & 5.10/5.10 \\
        LaS-Comp~\cite{Yan_2026_CVPR} & 2.55 & 3.26 & 0.63 & 7.10/5.90 & 5.50/5.40 & 5.90/5.50 \\
        \midrule
        ComAgent3D (ours) & \textbf{1.50} & \textbf{2.40} & \textbf{0.54} & \textbf{7.60}/\textbf{6.80} & \textbf{6.00}/\textbf{6.10} & \textbf{6.30}/\textbf{6.30} \\
        \bottomrule
    \end{tabular}
\end{table*}

\begin{table*}[t]
    \centering
    \caption{MLLM visual assessment on ScanNet~\cite{dai2017scannet},
    KITTI~\cite{kitti}, Waymo~\cite{Sun_2020_CVPR}, and LiDAR-Net~\cite{guo2024lidarnet}. Comp., Surf., and
    Detail are 10-point scores for structural completeness, surface integrity,
    and fine detail, respectively, in Astra/Neon order.}
    \label{tab:visual_assessment}
    \footnotesize
    \setlength{\tabcolsep}{1.5pt}
    \begin{tabular*}{\textwidth}{@{\extracolsep{\fill}}l*{12}{c}@{}}
        \toprule
        Method & \multicolumn{3}{c}{ScanNet (Astra/Neon)} & \multicolumn{3}{c}{KITTI (Astra/Neon)} & \multicolumn{3}{c}{Waymo (Astra/Neon)} & \multicolumn{3}{c}{LiDAR-Net (Astra/Neon)} \\
        \cmidrule(lr){2-4}\cmidrule(lr){5-7}\cmidrule(lr){8-10}\cmidrule(lr){11-13}
        & Comp.$\uparrow$ & Surf.$\uparrow$ & Detail$\uparrow$
        & Comp.$\uparrow$ & Surf.$\uparrow$ & Detail$\uparrow$
        & Comp.$\uparrow$ & Surf.$\uparrow$ & Detail$\uparrow$
        & Comp.$\uparrow$ & Surf.$\uparrow$ & Detail$\uparrow$ \\
        \midrule
        PoinTr~\cite{Pointr} & 6.20/5.50 & 4.10/4.25 & 4.70/4.75 & 5.20/5.20 & 3.10/3.90 & 3.80/4.20 & 5.90/5.80 & 3.90/4.00 & 4.20/4.50 & 6.00/4.86 & 3.86/3.57 & 4.29/3.71 \\
        SnowflakeNet~\cite{Snowflakenet} & 6.60/5.85 & 4.60/4.30 & 4.90/4.80 & 5.50/5.20 & 3.70/3.40 & 4.20/3.90 & 6.60/5.90 & 4.70/4.00 & 4.50/4.20 & 6.57/5.71 & 4.71/3.43 & 4.57/4.29 \\
        SVDFormer~\cite{SVDFormer} & 6.00/5.20 & 4.80/4.50 & 4.60/4.50 & 4.90/4.80 & 4.00/3.80 & 3.80/3.80 & 6.20/5.90 & 4.90/4.60 & 4.50/5.00 & 5.71/5.29 & 4.71/4.00 & 4.43/4.57 \\
        AdaPoinTr~\cite{AdaPoinTr} & 6.05/5.35 & 4.85/4.75 & 4.70/4.60 & 4.90/4.40 & 4.10/4.20 & 3.90/3.80 & 6.00/6.30 & 4.60/4.00 & 4.50/5.00 & 5.71/5.43 & 4.71/4.43 & 4.29/4.57 \\
        ComPC~\cite{compc} & 6.20/5.60 & 4.45/4.45 & 5.00/4.95 & 6.00/4.80 & 3.70/3.90 & 4.60/4.70 & 6.50/6.00 & 3.90/4.30 & 4.50/4.80 & 6.00/3.71 & 4.14/3.71 & 4.57/3.14 \\
        GenPC~\cite{genpc} & 6.10/5.20 & 3.95/4.10 & 4.90/4.70 & 5.40/5.00 & 3.90/4.00 & 4.20/4.10 & 6.20/5.70 & 4.20/4.30 & 4.60/4.70 & 5.71/3.86 & 3.86/2.86 & 4.43/3.43 \\
        LaS-Comp~\cite{Yan_2026_CVPR} & 7.05/\textbf{6.65} & \textbf{5.20}/\textbf{5.30} & \textbf{5.60}/\textbf{5.65} & 5.60/5.00 & 3.60/4.30 & 4.00/4.20 & 6.30/5.00 & 4.30/4.80 & 4.70/4.60 & 7.14/6.71 & \textbf{5.71}/6.29 & 5.43/6.14 \\
        \midrule
        ComAgent3D (ours) & \textbf{7.10}/6.25 & 4.95/5.00 & 5.55/5.60 & \textbf{6.40}/\textbf{6.10} & \textbf{4.80}/\textbf{4.90} & \textbf{4.80}/\textbf{5.20} & \textbf{7.40}/\textbf{7.20} & \textbf{5.30}/\textbf{5.50} & \textbf{5.60}/\textbf{6.20} & \textbf{7.43}/\textbf{8.43} & \textbf{5.71}/\textbf{7.29} & \textbf{6.00}/\textbf{7.14} \\
        \bottomrule
    \end{tabular*}
\end{table*}

\begin{figure*}[t]
    \centering
    \includegraphics[width=1\textwidth]{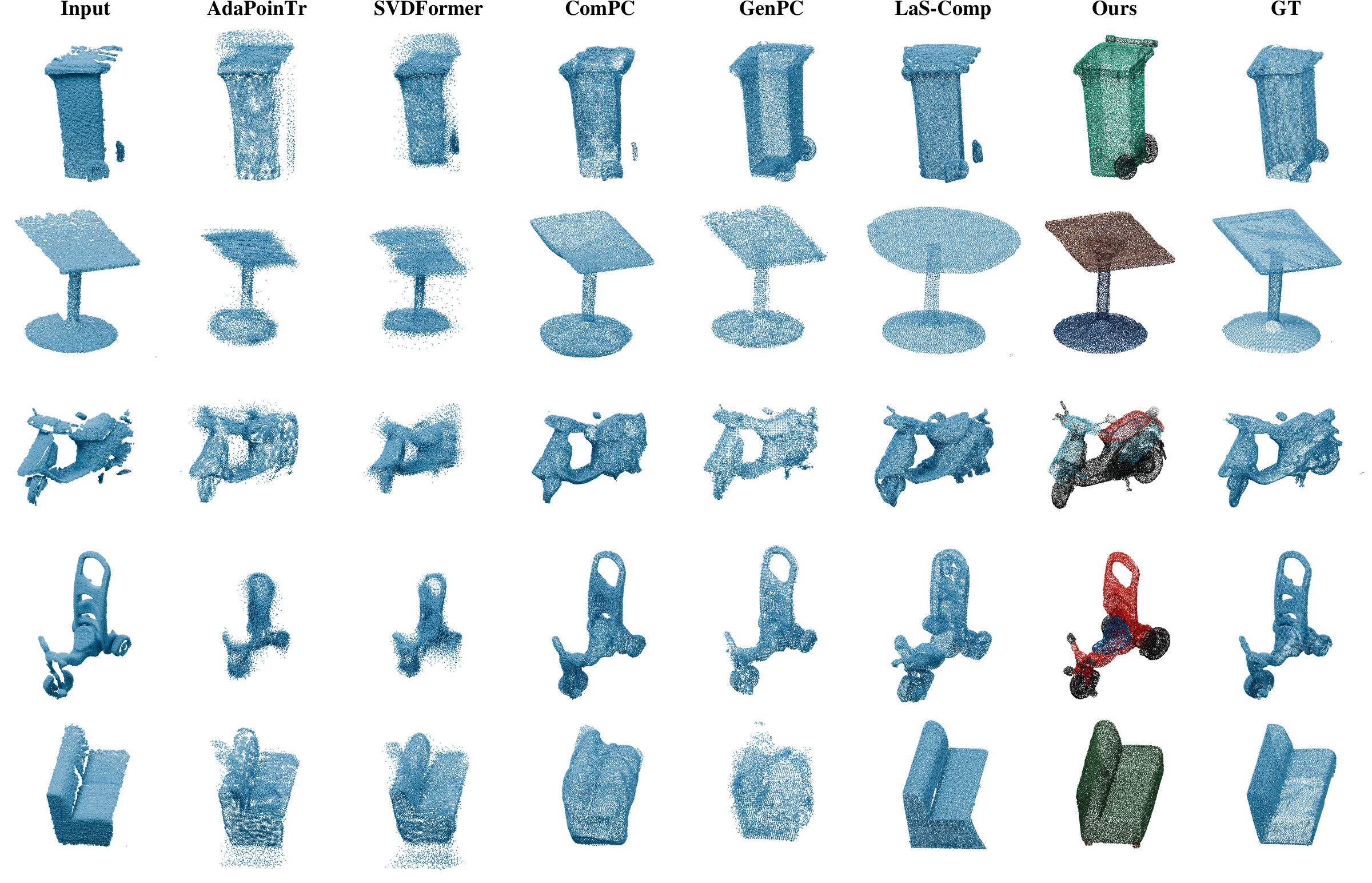}
    \caption{Visual comparison with recent
    methods~\cite{AdaPoinTr,SVDFormer,compc,genpc,Yan_2026_CVPR} on
    Redwood~\cite{redwood}. ComAgent3D preserves observed layouts while
    recovering complete, detailed structures.}
    \label{fig:exp_redwood}
\end{figure*}

\subsection{Implementation Details}
\label{sec:implementation_details}
Both the Prior Mining Agent and the Geometric Refinement Agent use GPT-6 Astra
as their reasoning core. For informative view selection, we sample 256
viewpoints on a Fibonacci sphere, rank them by visible point count, and render
$512\times512$ depth maps for up to 20 candidates separated by at least
$25^\circ$. Given the selected depth map and the agent's completion prompt,
GPT's native image generation synthesizes a complete RGB image. We segment the
foreground with RMBG-2.0 and reconstruct the complete 3D prior using the
1024-resolution Pixal3D~\cite{pixal3d} cascade with 12 sampling steps per
stage, uniformly sampling $10^5$ points from the resulting mesh.

For Global Shape Alignment, MoGe-2~\cite{wang2025moge2} estimates the monocular
point map and camera intrinsics from the same preprocessed image fed to
Pixal3D, and the silhouette energy in Eq.~\eqref{eq:registration_objective}
combines foreground IoU with a boundary leakage penalty. During Geometric
Refinement (up to 16 rounds), the agent inspects six shared views constructed
from four source views plus two auxiliary views obtained by rotating the first
camera by $\pm35^\circ$ about its right axis. Each part-level correction uses
three to five corresponding surface landmarks across two views. Finally,
surface detail recovery establishes one-to-one correspondences between the
refined shape and the partial observation across the four source views.

\subsection{Evaluation on Object Completion across Sensors}
\subsubsection{Baselines and Metrics}
We compare ComAgent3D against both supervised completion networks (PoinTr~\cite{Pointr},
SnowflakeNet~\cite{Snowflakenet}, SVDFormer~\cite{SVDFormer},
AdaPoinTr~\cite{AdaPoinTr}, and PCDreamer~\cite{pcdreamer}) and recent
zero-shot generative methods (ComPC~\cite{compc}, GenPC~\cite{genpc}, and
LaS-Comp~\cite{Yan_2026_CVPR}).

\noindent\textbf{Geometric Metrics.}
On Redwood, predictions and ground-truth point clouds are sampled to 16,384
points by farthest-point sampling. For our 3D asset collection, each object
uses the same point count for all methods and ground truth, capped at 16,384
and limited by the smallest prediction. We report
symmetric $\ell^1$ Chamfer Distance (CD), approximate Earth
Mover's Distance (EMD), and unscaled
Density-aware Chamfer Distance (DCD)~\cite{wu2021densityaware} to capture both global shape accuracy
and local point-density consistency.

\noindent\textbf{MLLM Visual Assessment.}
To complement geometric distances, especially on real scans without complete
ground truth, we conduct a blinded visual evaluation using GPT-6 Astra and
Gemini 4 Neon. Both evaluators use the same rendered inputs and
criterion-specific prompts. Each
candidate completion is subsampled to at most 16,384 points and rendered under
identical camera poses, framing, and point styling onto two six-view image
boards: the completed point cloud alone and the same views overlaid with the
partial scan. Each evaluator scores each anonymized candidate independently on a 1--10
scale (from severe failure to no noticeable defect). The criteria are:
\begin{itemize}
    \item \textbf{Structural Completeness (Comp.):} \emph{``Evaluate the
    completeness, proportions, and overall structural plausibility of the
    reconstructed object.''}
    \item \textbf{Surface Integrity (Surf.):} \emph{``Assess continuity,
    curvature, thickness, part boundaries, and openings across six views;
    penalize holes, floating fragments, doubled sheets, ragged patches, bulges,
    and excessive smoothing.''}
    \item \textbf{Fine Detail (Detail):} \emph{``Evaluate the fidelity
    and sharpness of fine-grained local parts, edges, and junctions.''}
\end{itemize}
Comp. is evaluated with both boards, while Surf. uses only the completion
board. Detail uses both boards for RGB-D and LiDAR scans and the completion
board for simulated scans, whose overlays distinguish first-hit measurements
from added spurious points. Scores are averaged over objects and reported as
$a/b$, where $a$ is the Astra score and $b$ is the Neon score.

\subsubsection{Results on RGB-D Scans}
We evaluate real-world indoor completion on two RGB-D benchmarks:
Redwood~\cite{redwood}, where single-view depth scans serve as partial inputs
and multi-frame reconstructions as ground truth following~\cite{sds-complete};
and ScanNet~\cite{dai2017scannet}.

Table~\ref{tab:redwood} reports the quantitative comparison on Redwood.
Supervised models suffer noticeably from the domain shift to real scans,
exhibiting large geometric errors and poor visual quality. While zero-shot
generative methods narrow this gap, ComAgent3D achieves the lowest geometric
errors and the highest or joint-highest visual scores under both evaluators.
In particular, compared with our conference version GenPC~\cite{genpc},
ComAgent3D reduces CD by $14\%$, lowers both EMD and DCD by $17\%$, and
improves all three visual scores under both evaluators, highlighting the
advantage of replacing a fixed pipeline with closed-loop agentic reasoning.

On ScanNet in Table~\ref{tab:visual_assessment}, ComAgent3D achieves the
highest structural completeness under Astra, while LaS-Comp leads under Neon.
LaS-Comp also obtains the highest surface-integrity and fine-detail scores
under both evaluators. ComAgent3D closely follows on fine detail, scoring
5.55/5.60 compared with LaS-Comp's 5.60/5.65.

\begin{figure*}[!t]
    \centering
    \includegraphics[width=\textwidth]{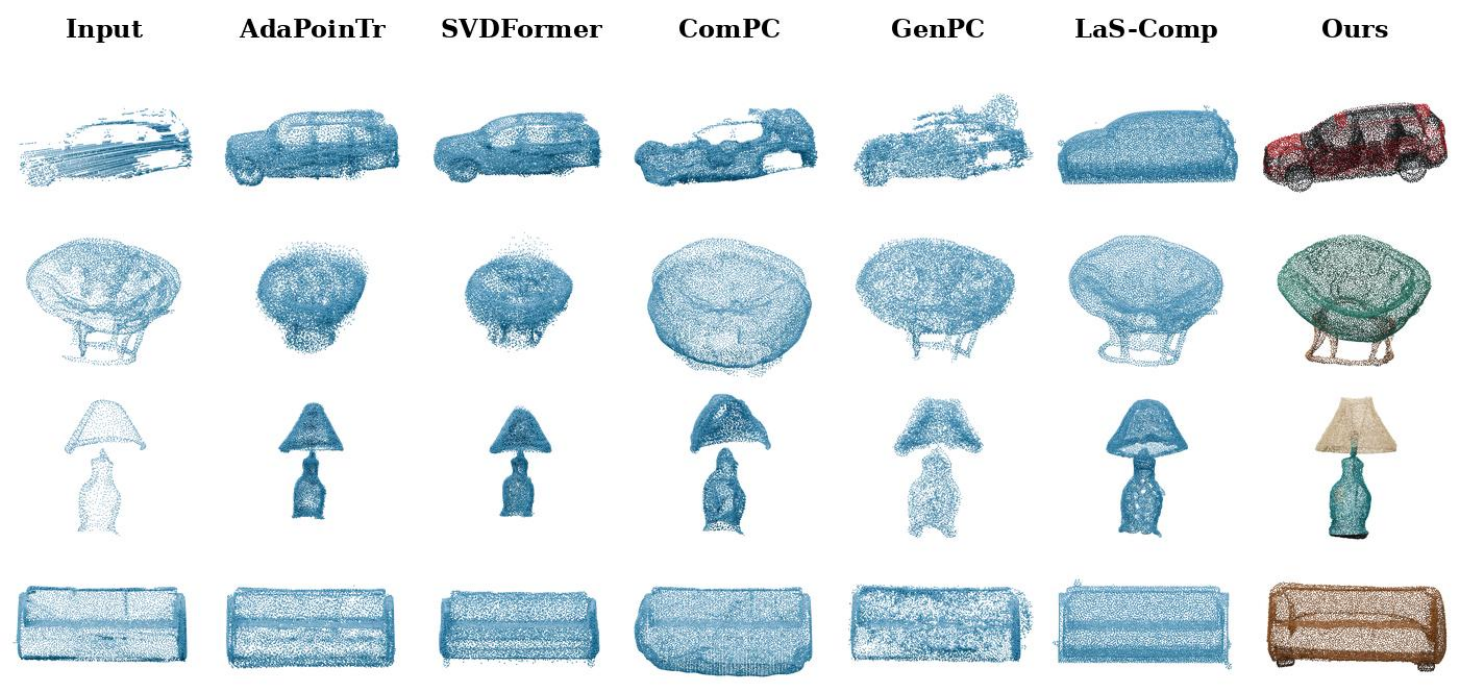}
    \setlength{\abovecaptionskip}{3pt}
    \vspace{-8pt}
    \caption{Visual comparison with recent
    methods~\cite{AdaPoinTr,SVDFormer,compc,genpc,Yan_2026_CVPR} on
    ScanNet~\cite{dai2017scannet}. Our method produces cleaner, more faithful
    completions under noisy real-world observations.}
    \label{fig:exp_scannet}
\end{figure*}

Qualitative results in Fig.~\ref{fig:exp_redwood} and Fig.~\ref{fig:exp_scannet}
further illustrate these gains. On Redwood (Fig.~\ref{fig:exp_redwood}),
supervised baselines produce noisy, over-smoothed reconstructions and fail on
unfamiliar geometries such as the scooter and tricycle. Generative baselines
yield cleaner surfaces but often deviate from observed structure: on the wheelie
bin, they miss or deform the rear wheels despite visible point clusters at the
base; on the pedestal table, LaS-Comp alters the observed square tabletop into
a round one; and GenPC loses fine parts on the scooter and collapses the sofa
into a diffuse, noisy point cloud. In contrast, ComAgent3D faithfully preserves
the observed layout (retaining the square tabletop, central post, and circular
base) while recovering crisp missing parts such as the bin's wheels and the
fine frame details of the scooter and tricycle. On ScanNet
(Fig.~\ref{fig:exp_scannet}), ComPC collapses the car body and over-inflates
the rounded chair into a solid mass, GenPC produces sparse, noisy surfaces on
the car and sofa, LaS-Comp over-smooths the car into a featureless hull without
clear wheel wells, and supervised models shrink and blur the lamp shade and
base. ComAgent3D follows the observed roofline to complete the car with clear
wheels, reconstructs the slender curved supports and open ring base beneath the
chair seat, and preserves clean silhouettes on both the lamp and the sofa.

\subsubsection{Results on LiDAR Scans}
\begin{figure*}[!t]
    \centering
    \includegraphics[width=\textwidth]{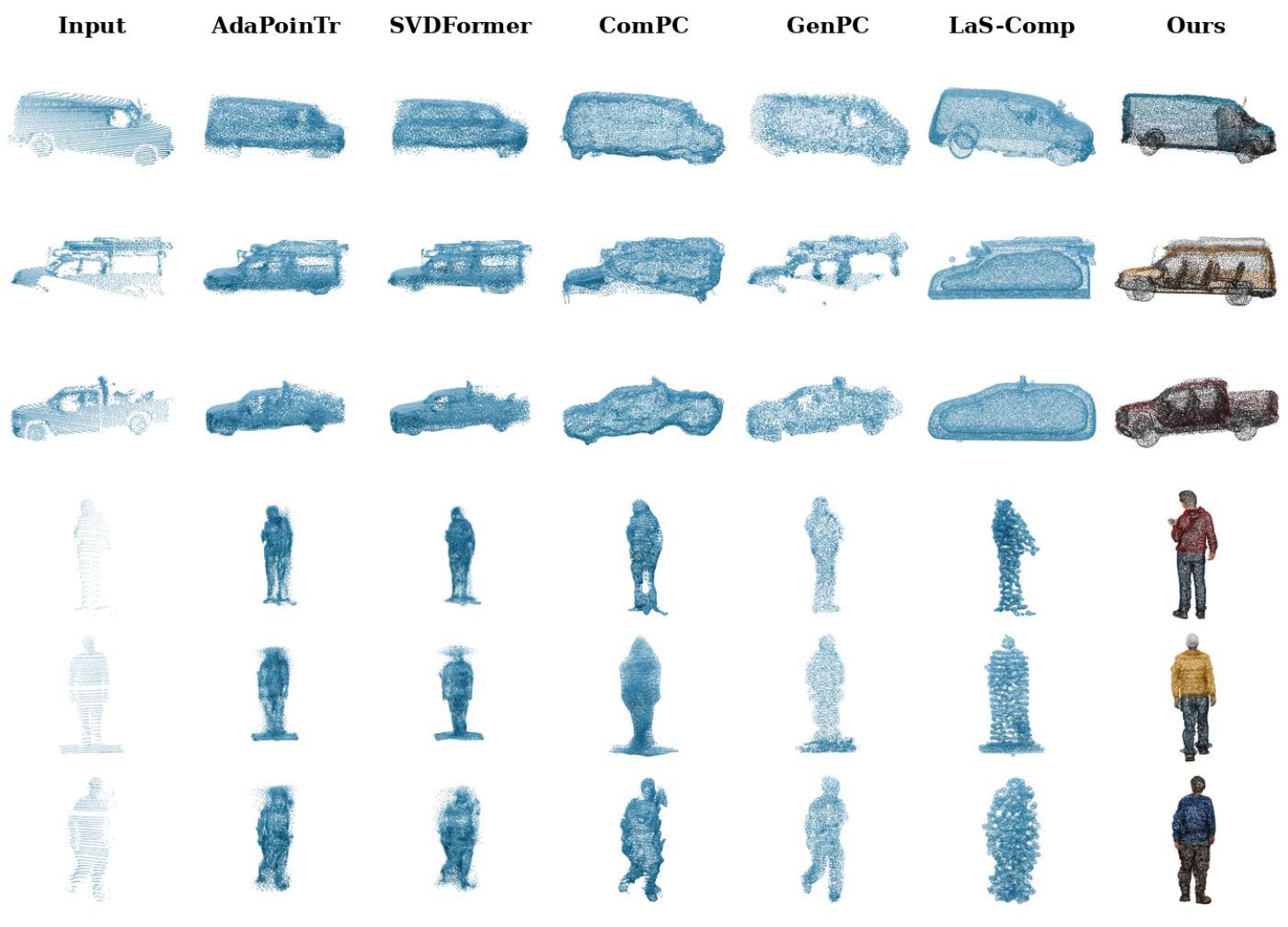}
    \setlength{\abovecaptionskip}{3pt}
    \vspace{-8pt}
    \caption{Visual comparison with recent
    methods~\cite{AdaPoinTr,SVDFormer,compc,genpc,Yan_2026_CVPR} on sparse
    outdoor LiDAR scans from KITTI~\cite{kitti} and Waymo~\cite{Sun_2020_CVPR}.}
    \label{fig:exp_waymo}
\end{figure*}

Outdoor LiDAR scans present a much harsher completion regime characterized by
extreme sparsity and single-sided returns. Fig.~\ref{fig:exp_waymo} presents
qualitative comparisons on vehicle and pedestrian instances from
KITTI~\cite{kitti} and Waymo~\cite{Sun_2020_CVPR}. As shown in
Table~\ref{tab:visual_assessment}, ComAgent3D obtains the highest structural
completeness, surface integrity, and fine-detail scores on both datasets
under both evaluators.
Under such sparse evidence, supervised baselines lose fine vehicle contours
and collapse pedestrians into amorphous silhouettes, while ComPC produces
coarse, distorted bodies that drift from the observed scanlines. GenPC leaves
sparse, hollow vehicle shells and blurred human outlines, whereas LaS-Comp
flattens the pickup truck's stepped cargo bed into a rounded generic car and
breaks pedestrians into fragmented, noisy clusters. ComAgent3D reconstructs
coherent, recognizable shapes across both categories: on vehicles, it
recovers clean cabins, wheel wells, and the distinct step between the raised
cab and cargo bed of the pickup truck; on pedestrians, it synthesizes
articulated arms, legs, and head-shoulder profiles even when only a handful
of LiDAR returns fall along the limbs.

\begin{figure*}[tp]
    \centering
    \includegraphics[width=\textwidth]{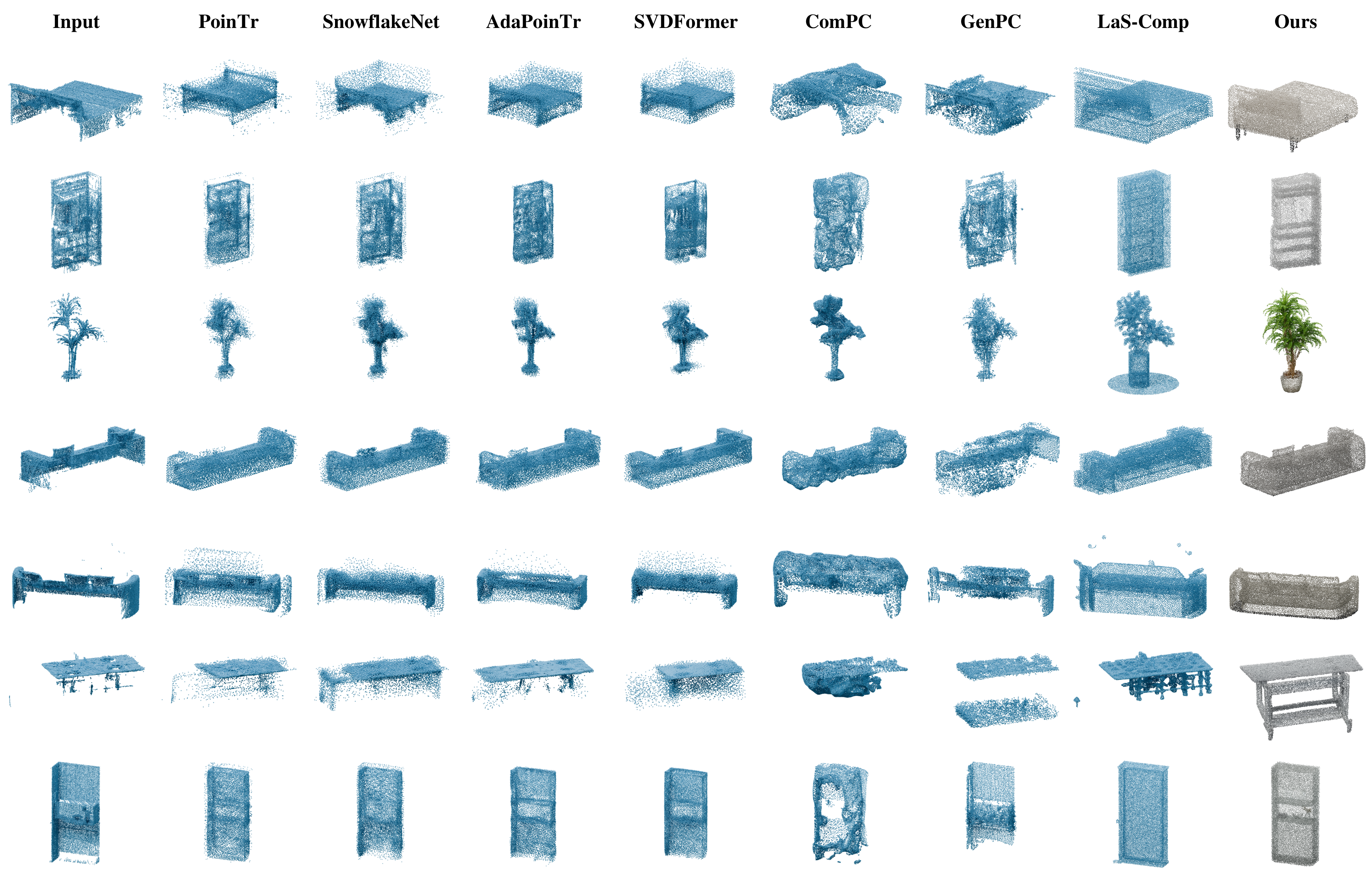}
    \setlength{\abovecaptionskip}{3pt}
    \caption{Visual comparison with recent
    methods~\cite{Pointr,Snowflakenet,AdaPoinTr,SVDFormer,compc,genpc,Yan_2026_CVPR}
    on indoor LiDAR scans from LiDAR-Net~\cite{guo2024lidarnet}.}
    \label{fig:exp_lidarnet}
\end{figure*}

We also evaluate ComAgent3D on indoor LiDAR scans from
LiDAR-Net~\cite{guo2024lidarnet}. Both evaluators rank ComAgent3D first
in structural completeness and fine detail (Table~\ref{tab:visual_assessment}).
For surface integrity, Neon gives ComAgent3D the highest score, while
Astra rates it on par with LaS-Comp.
In Fig.~\ref{fig:exp_lidarnet}, the
tabletop is largely visible, but only fragments of its supports are
observed. Supervised methods leave the supports incomplete, while ComPC
and LaS-Comp produce irregular clusters beneath the tabletop. GenPC
generates two disconnected horizontal surfaces. ComAgent3D reconstructs
two end frames connected by horizontal rails. It also
separates individual leaves in the potted plant, where several baselines
merge the foliage into dense clumps. These examples show how a complete
shape prior, refined against the scan, helps recover both occluded
structures and fine details.

\subsubsection{Results on Synthetic Data}
To evaluate open-vocabulary generalization beyond standard indoor and driving
categories, we construct a 3D asset collection combining AI-generated shapes
from Meshy~\cite{meshy} and artist-created models from online repositories,
and simulate partial scans of these assets. To mimic secondary returns in
real scans, we randomly select a subset of observed points and add a
spurious point at a random distance beyond each selected point along
the same viewing ray. Complete asset geometry provides the ground truth.

Table~\ref{tab:asset_collection} presents the quantitative comparison on our 3D
asset collection. Because these shapes span diverse, out-of-distribution
topologies rarely encountered during training, supervised methods suffer large
geometric errors and low visual quality. Among zero-shot approaches, ComAgent3D
achieves the lowest CD, EMD, and DCD as well as the highest surface-integrity
and fine-detail scores under both evaluators. For structural completeness,
it ties ComPC under Astra and leads all baselines under Neon.
In particular, it lowers EMD by $19.3\%$ relative to the strongest geometric
baseline GenPC and outperforms both ComPC and GenPC by 1.00/1.25 points on
surface integrity, reflecting cleaner surfaces and stronger resistance to
spurious-point noise.

\begin{figure*}[tp]
    \centering
    \includegraphics[width=0.97\textwidth]{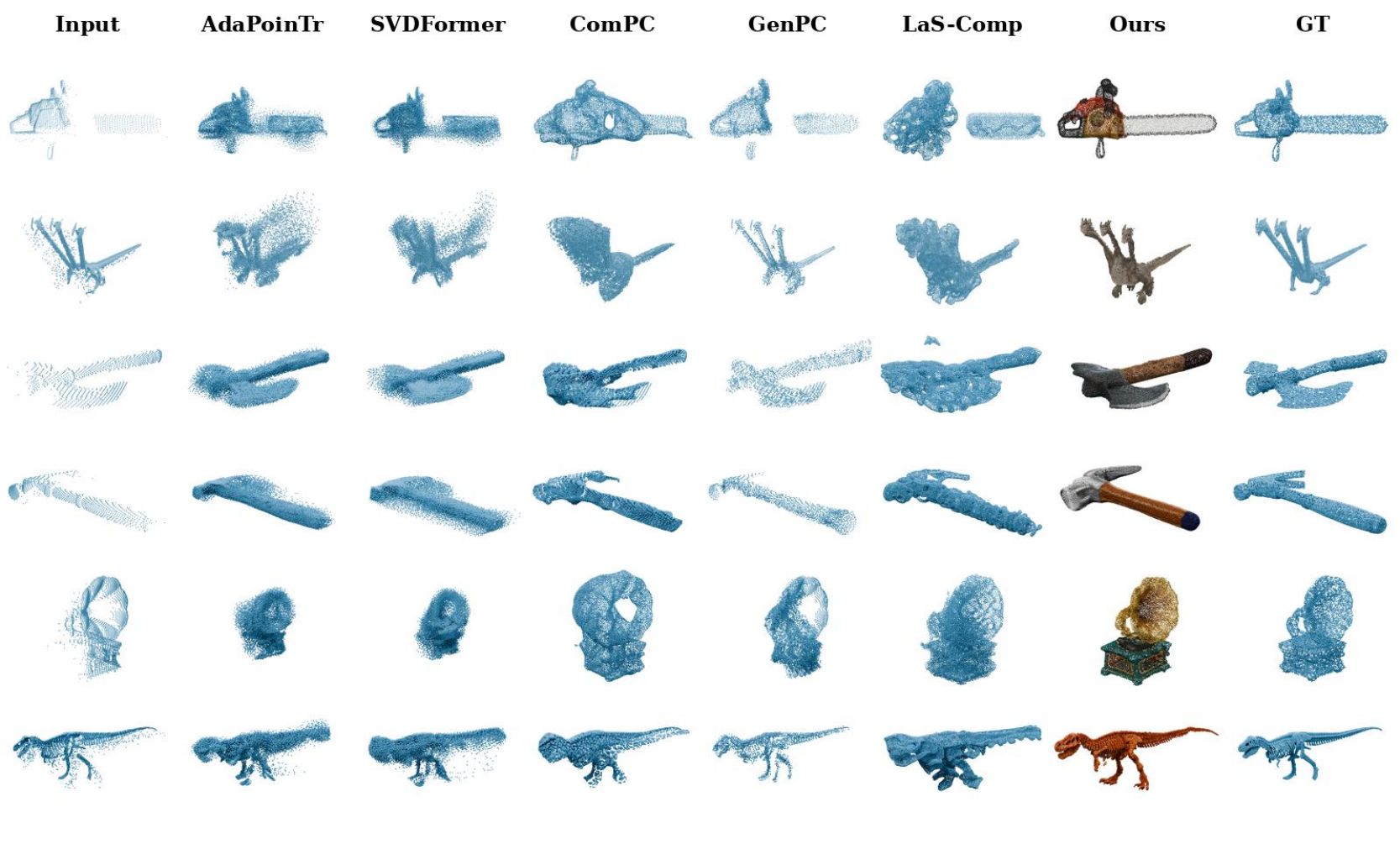}
    \setlength{\abovecaptionskip}{3pt}
    \vspace{-8pt}
    \caption{Visual comparison with recent
    methods~\cite{AdaPoinTr,SVDFormer,compc,genpc,Yan_2026_CVPR} on simulated
    scans of our 3D asset collection. ComAgent3D suppresses spurious outliers
    while recovering complete parts and fine structures.}
    \label{fig:exp_asset_collection}
\end{figure*}

Fig.~\ref{fig:exp_asset_collection} illustrates the recovery of open topologies
and thin parts under spurious-point perturbations. Supervised baselines retain
surrounding outliers and lose distinct structures on the multi-headed creature
and dinosaur skeleton. Among generative methods, ComPC merges the creature's
necks and thickens the gramophone horn, GenPC leaves disconnected or missing
thin parts such as the chainsaw bar and tool handles, and LaS-Comp produces
bloated, uneven surfaces that engulf fine anatomy such as the dinosaur ribs.
Guided by structural reasoning and multi-view geometric refinement, ComAgent3D
suppresses spurious outliers and retains observed layouts while recovering the
intact chainsaw guide bar, separated creature necks, axe blade, hammer handle,
flared gramophone horn, and articulated dinosaur skeleton.

\begin{table*}[t]
    \centering
    \caption{Quantitative results on simulated scans of our 3D asset
    collection with spurious-point perturbations. CD and EMD are scaled by $10^2$, DCD is unscaled, and Comp.,
    Surf., and Detail report 10-point MLLM visual scores in Astra/Neon order.}
    \label{tab:asset_collection}
    \small
    \setlength{\tabcolsep}{9pt}
    \begin{tabular}{lccc|ccc}
        \toprule
        \multirow{2}{*}{Method} & \multicolumn{3}{c}{Geometric metrics} & \multicolumn{3}{c}{MLLM scores (Astra/Neon)} \\
        \cmidrule(lr){2-4}\cmidrule(lr){5-7}
        & CD$\downarrow$ & EMD$\downarrow$ & DCD$\downarrow$ & Comp.$\uparrow$ & Surf.$\uparrow$ & Detail$\uparrow$ \\
        \midrule
        PoinTr~\cite{Pointr} & 2.60 & 5.21 & 0.72 & 5.17/4.42 & 3.25/3.58 & 4.08/3.50 \\
        SnowflakeNet~\cite{Snowflakenet} & 2.73 & 5.40 & 0.74 & 5.50/4.50 & 3.50/3.67 & 4.00/3.33 \\
        SVDFormer~\cite{SVDFormer} & 4.16 & 6.53 & 0.80 & 4.67/4.25 & 3.83/3.83 & 3.92/3.58 \\
        AdaPoinTr~\cite{AdaPoinTr} & 4.06 & 6.34 & 0.79 & 4.42/4.08 & 4.00/3.75 & 3.58/3.50 \\
        ComPC~\cite{compc} & 2.31 & 3.98 & 0.66 & \textbf{7.17}/5.33 & 4.83/5.00 & 5.83/4.50 \\
        GenPC~\cite{genpc} & 2.16 & 3.53 & 0.62 & 6.67/5.58 & 4.83/5.00 & 5.50/4.50 \\
        LaS-Comp~\cite{Yan_2026_CVPR} & 2.48 & 4.21 & 0.70 & 6.67/4.75 & 4.33/3.92 & 5.08/3.83 \\
        \midrule
        ComAgent3D (ours) & \textbf{2.14} & \textbf{2.85} & \textbf{0.60} & \textbf{7.17}/\textbf{6.25} & \textbf{5.83}/\textbf{6.25} & \textbf{6.08}/\textbf{5.75} \\
        \bottomrule
    \end{tabular}
\end{table*}

\subsection{Evaluation on Single-Image Scene Reconstruction}
\subsubsection{Dataset and Evaluation Metrics}
We compare ComAgent3D with representative single-image 3D scene reconstruction
methods: Hunyuan3D~\cite{zhao2025hunyuan3d20}, MIDI-3D~\cite{midi},
Gen3DSR~\cite{ardelean2025gen3dsr}, and
PartCrafter~\cite{lin2025partcrafter}. Quantitative evaluation is conducted
on 3D-FRONT~\cite{fu20213d, fu20203dfuture3dfurnitureshape}, adopting the
100-scene test subset curated by Gen3DSR~\cite{ardelean2025gen3dsr} from
\cite{liu2022highfidelitysingleviewholisticreconstruction}, which filters out
extreme occlusions and scenes with very few objects. Following standard
protocol, predicted and ground-truth scene point clouds are normalized into
$[-0.5, 0.5]^3$ and aligned via ICP before computing scene-level $\ell^2$
Chamfer Distance (CD-S) and scene-level F-Score (F-Score-S) at thresholds
$\tau{=}0.1$ and $0.01$.

\begin{table}[t]
    \centering
    \caption{Quantitative results on 3D-FRONT~\cite{fu20213d}. CD-S denotes
    scene-level $\ell^2$ Chamfer distance, and F-Score-S is evaluated at
    thresholds $\tau{=}0.1$ and $0.01$.}
    \label{tab:comparison}
    \small
    \setlength{\tabcolsep}{3.5pt}
    \begin{tabular}{lccc}
        \toprule
        Method & CD-S$\downarrow$ & F-Score-S(0.1)$\uparrow$ & F-Score-S(0.01)$\uparrow$ \\
        \midrule
        Hunyuan3D~\cite{zhao2025hunyuan3d20} & 0.122 & 53.70 & 8.09 \\
        MIDI-3D~\cite{midi} & 0.112 & 56.47 & 8.66 \\
        Gen3DSR~\cite{ardelean2025gen3dsr} & 0.089 & 69.10 & 12.23 \\
        PartCrafter~\cite{lin2025partcrafter} & 0.139 & 51.51 & 8.67 \\
        \midrule
        ComAgent3D (ours) & \textbf{0.076} & \textbf{73.50} & \textbf{16.82} \\
        \bottomrule
    \end{tabular}
\end{table}

\subsubsection{Quantitative Results}
Table~\ref{tab:comparison} summarizes the quantitative results on 3D-FRONT.
ComAgent3D consistently outperforms all competing single-image scene
reconstruction methods across every metric. Compared with the runner-up
Gen3DSR, ComAgent3D lowers scene-level CD-S by $14.6\%$ from 0.089 to 0.076 and
improves F-Score-S at $\tau{=}0.1$ by 4.40 points. The advantage becomes even
more pronounced under the stricter threshold $\tau{=}0.01$, where ComAgent3D
raises F-Score-S from 12.23 to 16.82, representing a $37.5\%$ relative gain.
These improvements reflect both higher per-instance geometric fidelity and more
accurate object placement within the shared scene camera frame.

\begin{figure*}[t]
    \centering
    \includegraphics[width=\textwidth]{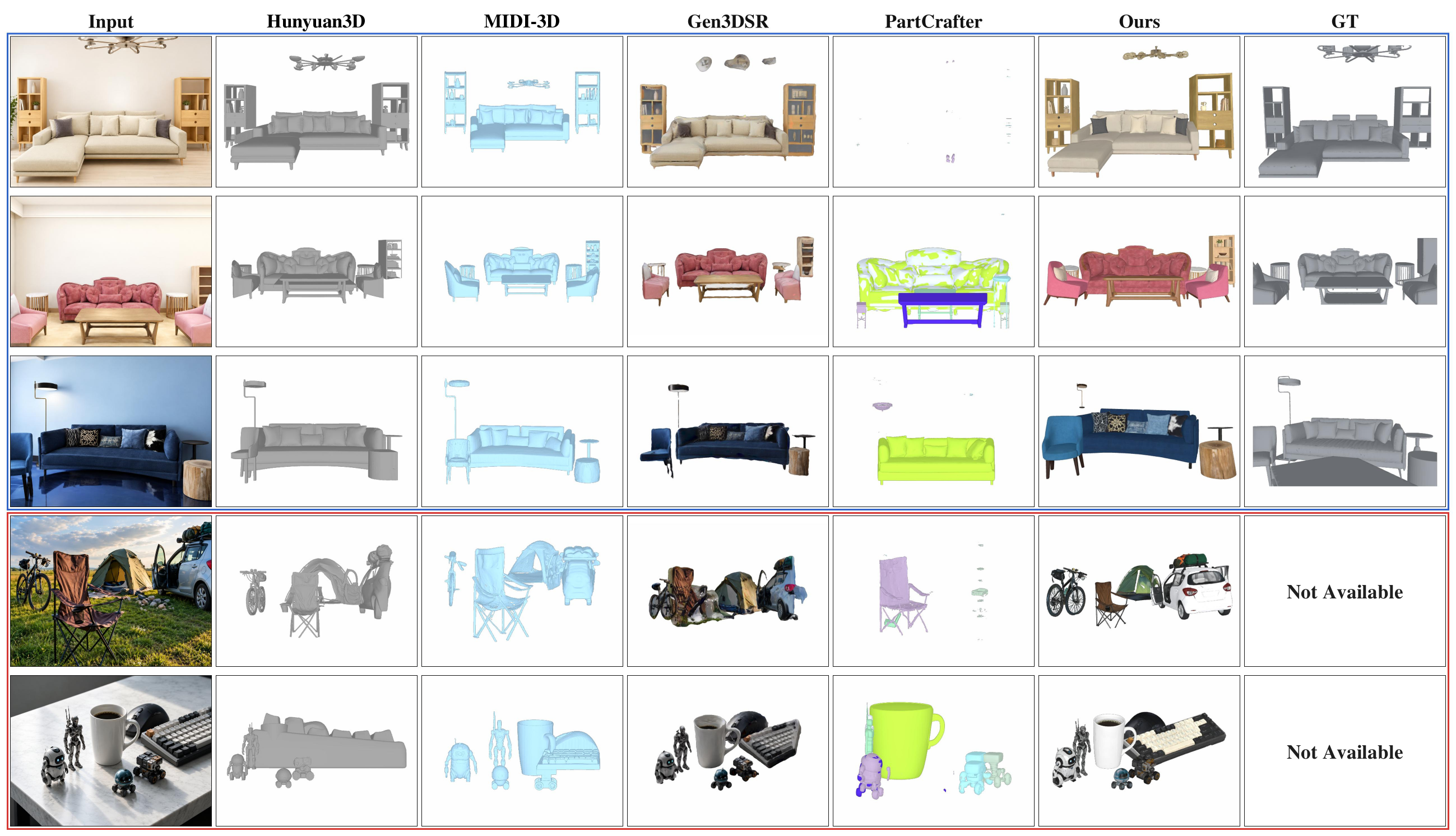}
    \caption{Qualitative scene comparison with recent
    methods~\cite{zhao2025hunyuan3d20,midi,ardelean2025gen3dsr,lin2025partcrafter} on 3D-FRONT test
    scenes (blue box) and out-of-domain AI-generated images (red box).}
    \label{fig:exp_scene}
\end{figure*}

\subsubsection{Qualitative Results}
Fig.~\ref{fig:exp_scene} compares scene reconstructions on 3D-FRONT indoor
rooms (top three rows) and out-of-domain AI-generated images (bottom two rows).
On 3D-FRONT, PartCrafter frequently fails to recover the full room layout,
collapsing on the first scene and dropping peripheral furniture such as the
left armchair in the third row. MIDI-3D produces untextured shapes with distorted
fine fixtures (e.g., the ceiling chandelier in row 1), while Gen3DSR fragments
the chandelier and misaligns boundary-cropped armchairs (rows 2--3). By
completing each instance in a unified camera frame, ComAgent3D recovers both
global room layout and fine object details, faithfully reconstructing partially
truncated furniture at image boundaries. On the out-of-domain camping and
tabletop scenes (rows 4--5), PartCrafter collapses to isolated fragments, and
MIDI-3D and Gen3DSR heavily distort or merge complex items such as the bicycle,
open-door vehicle, and keyboard. ComAgent3D generalizes cleanly in a zero-shot
manner, preserving crisp individual geometry and accurate relative placement
across all objects.

\begin{figure*}[!t]
    \centering
    \includegraphics[width=\textwidth,height=0.84\textheight,keepaspectratio]{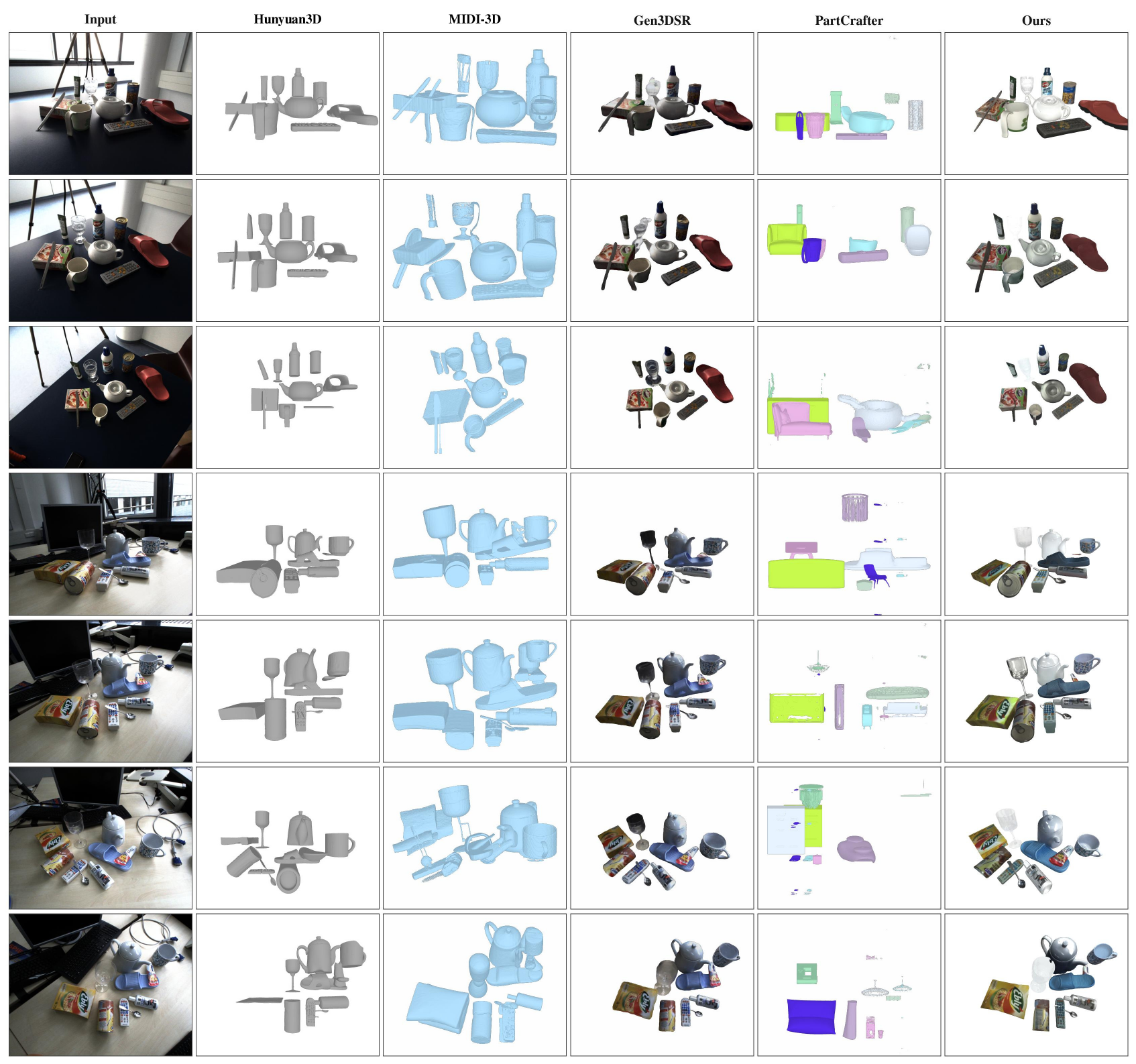}
    \caption{Qualitative scene comparison with recent
    methods~\cite{midi,ardelean2025gen3dsr,lin2025partcrafter,zhao2025hunyuan3d20}
    on cluttered real-world scenes from HouseCat6D~\cite{Jung_2024_CVPR}. The
    first three rows and last four rows show multi-view observations of two
    household tabletop scenes.}
    \label{fig:exp_housecat6d}
\end{figure*}

\noindent\textbf{Real-world cluttered scenes on HouseCat6D.}
We further test generalization to real indoor captures on
HouseCat6D~\cite{Jung_2024_CVPR}, a robotics-oriented dataset of cluttered
tabletop scenes (Fig.~\ref{fig:exp_housecat6d}). Because HouseCat6D differs
markedly from synthetic room-scale training sets, PartCrafter fails to
generalize and hallucinates furniture-like blocks, while MIDI-3D produces coarse,
oversized meshes with heavy inter-object overlap. Hunyuan3D loses fine
structures and suffers from layout drift, and Gen3DSR exhibits distorted thin
or transparent items (such as the wine glass and teapot spout) alongside
interpenetration in dense clutter. Across all viewpoints of both scenes,
ComAgent3D recovers sharp object geometry, accurate relative scales, and clean
spatial separation among tightly packed household items.

\subsection{Ablation Study}
\label{sec:ablation}
We compare direct MLLM point-cloud completion with component ablations of
ComAgent3D on Redwood~\cite{redwood} under the same evaluation protocol
(Table~\ref{tab:ablation_redwood}). Overall, Global Shape Alignment and
Review and Rollback prevent catastrophic failure where CD exceeds 9.0, while
the remaining components progressively reduce geometric error from 2.01 to
1.50. We discuss variants A--G below.

\begin{table}[t]
    \centering
    \caption{Ablation study on Redwood~\cite{redwood}. CD and EMD are scaled by
    $10^2$, and DCD is unscaled.}
    \label{tab:ablation_redwood}
    \small
    \setlength{\tabcolsep}{3pt}
    \begin{tabular}{@{}lrrr@{}}
        \toprule
        Variant & CD $\downarrow$ & EMD $\downarrow$ & DCD $\downarrow$ \\
        \midrule
        A: Direct MLLM Completion & 1.75 & 2.69 & 0.57 \\
        B: w/o Prior Mining Agent & 2.01 & 2.99 & 0.59 \\
        C: w/o Geometric Refinement & 1.74 & 2.70 & 0.58 \\
        D: w/o Fusion & 1.60 & 2.51 & 0.56 \\
        E: Single-view Feedback & 1.68 & 2.65 & 0.57 \\
        F: w/o Review and Rollback & 9.07 & 9.86 & 0.71 \\
        G: w/o Global Shape Alignment & 9.52 & 12.65 & 0.91 \\
        \midrule
        ComAgent3D (ours) & \textbf{1.50} & \textbf{2.40} & \textbf{0.54} \\
        \bottomrule
    \end{tabular}
\end{table}

\begin{figure}[t]
    \centering
    \includegraphics[width=\columnwidth]{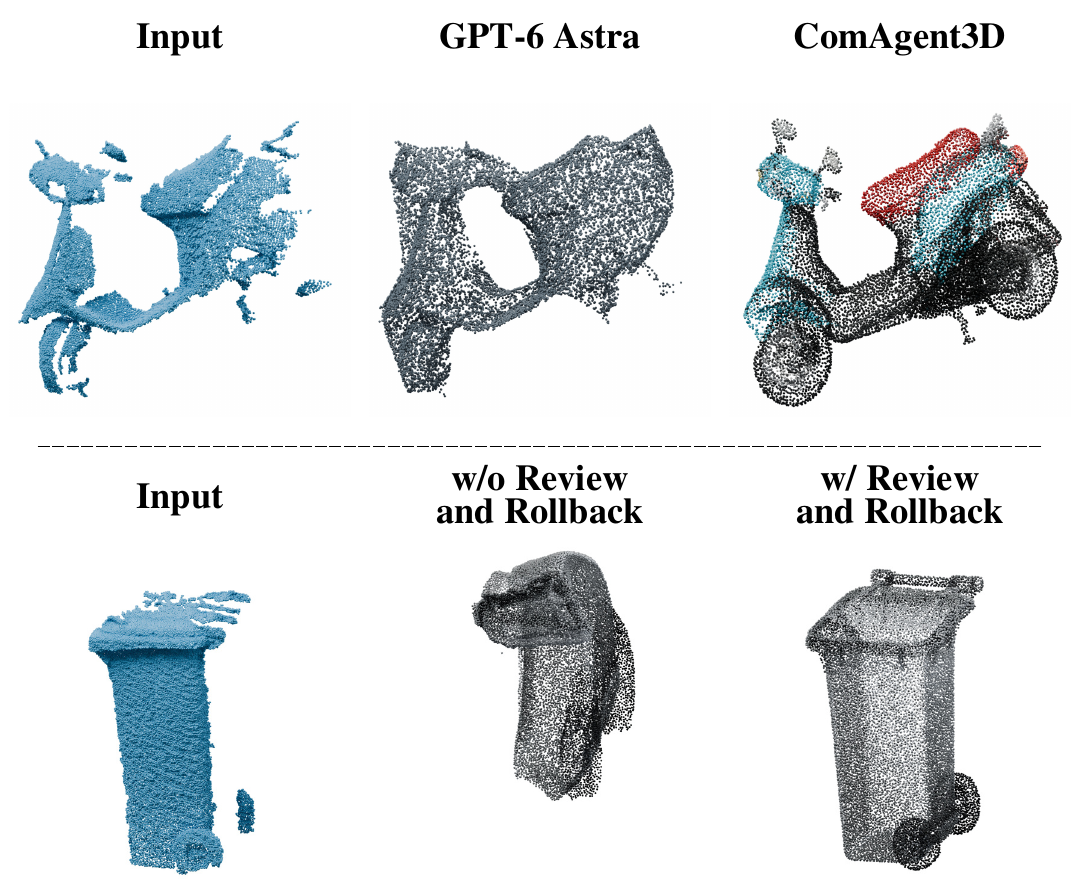}
    \caption{Qualitative ablations on Redwood~\cite{redwood}. Top: direct MLLM
    completion (Variant A) vs.\ ComAgent3D on the scooter scan. Bottom: effect
    of review and rollback (Variant F) on the trash bin scan.}
    \label{fig:ablation_direct_and_review}
\end{figure}

\noindent\textbf{Direct MLLM Completion (Variant A).}
In variant A, GPT-6 Astra infers the object category directly from the partial
scan and uses a code-as-policy strategy to synthesize missing points from
elementary primitives, appending them to the raw input without revising
existing measurements. Retaining the raw scan keeps its CD at 1.75 compared
with 1.50 for ComAgent3D, yet input noise and spurious returns remain
uncorrected, and primitive approximation fails on curved surfaces and
interconnected parts. As shown in the top row of
Fig.~\ref{fig:ablation_direct_and_review}, Astra outlines the coarse scooter
silhouette yet leaves missing wheels, a sparse, irregular body shell, and
residual scan noise, whereas ComAgent3D couples generative priors with
closed-loop geometric refinement to produce a clean, complete shape.

\begin{figure}[t]
    \centering
    \includegraphics[width=0.30\columnwidth,trim=40 45 40 80,clip]{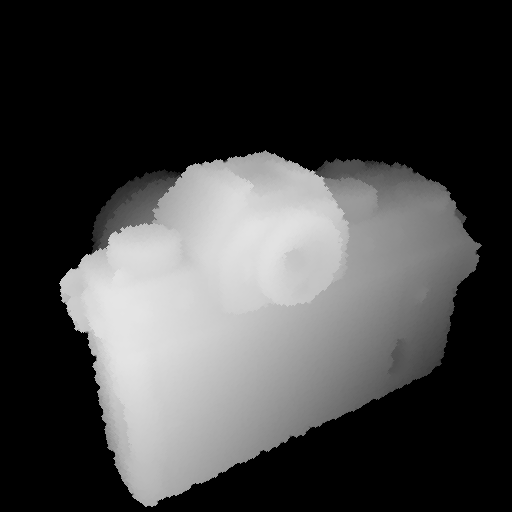}\hfill
    \includegraphics[width=0.30\columnwidth,trim=40 45 40 80,clip]{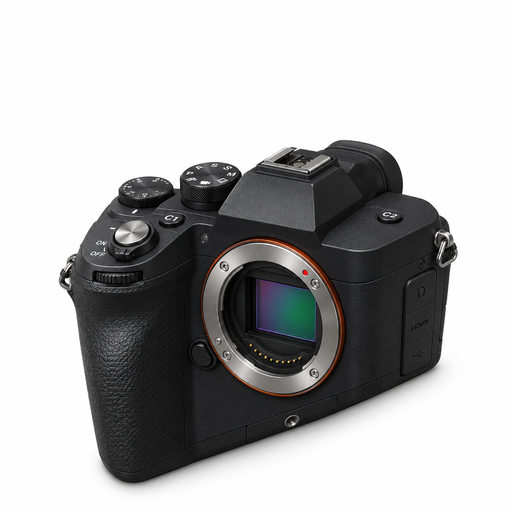}\hfill
    \includegraphics[width=0.30\columnwidth,trim=40 45 40 80,clip]{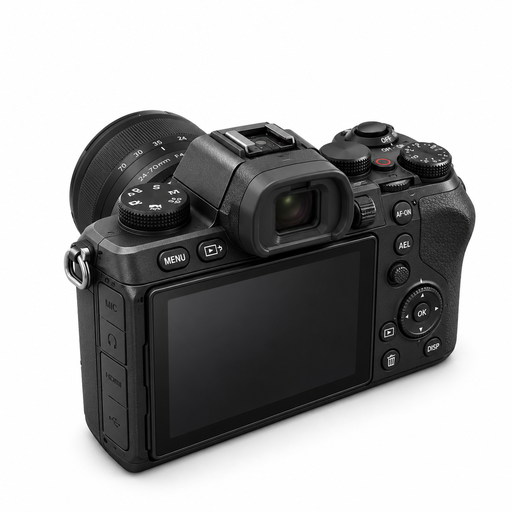}
    \setlength{\abovecaptionskip}{3pt}
    \caption{Qualitative ablation of the Prior Mining Agent on a simulated
    camera scan. From left to right: input depth, completion without the agent,
    and completion with the agent.}
    \label{fig:ablation_prior_agent}
\end{figure}

\noindent\textbf{Prior Mining Agent (Variant B).}
In variant B, we remove the Prior Mining Agent and instead rely on a basic
completion prompt with the first generated image, without depth interpretation
or iterative review. This causes CD to degrade from 1.50 to 2.01 and EMD from
2.40 to 2.99. As illustrated on the simulated camera scan in
Fig.~\ref{fig:ablation_prior_agent}, naive generation misinterprets the viewing
direction and hallucinates an exposed front lens mount, whereas the Prior
Mining Agent recognizes the rear viewpoint and generates a consistent camera
body with an attached lens.

\noindent\textbf{Geometric Refinement Agent (Variant C).}
In variant C, we bypass the Geometric Refinement Agent and pass the globally
aligned prior directly to fusion. Performance drops across all metrics, with CD
rising from 1.50 to 1.74 and EMD from 2.40 to 2.70. Although the mined prior
provides a plausible complete topology, agent-guided local refinement is
necessary to resolve instance-specific discrepancies in part pose, proportion,
and surface geometry.

\noindent\textbf{Surface Detail Fusion (Variant D).}
Regularized deformation preserves global smoothness but can slightly attenuate
fine details present in the raw scan. Removing the final fusion step in
variant D increases CD from 1.50 to 1.60 and EMD from 2.40 to 2.51, confirming
that deterministic fusion effectively transfers fine observed surface details
onto the refined geometry.

\noindent\textbf{Multi-view Feedback (Variant E).}
In variant E, we restrict visual feedback to the single acquisition view while
retaining multi-view geometric checks. This leads to a consistent drop in
accuracy, raising CD to 1.68 and EMD to 2.65. Single-view inspection suffers
from depth ambiguity and self-occlusion, whereas six-view feedback enables the
agent to diagnose part mismatches and verify proposed edits from complementary
angles.

\noindent\textbf{Review and Rollback (Variant F).}
Removing MLLM update verification and rollback in variant F, so that every
numerically valid edit is accepted open-loop, causes catastrophic degradation:
CD surges more than sixfold from 1.50 to 9.07, and EMD climbs to 9.86. As shown
in the bottom row of Fig.~\ref{fig:ablation_direct_and_review}, unchecked edits accumulate error
and bend the trash bin away from its upright observation, whereas review and
rollback reject destructive proposals and preserve global integrity. This
directly validates our core design motivation that closed-loop visual
verification is indispensable for reliable agentic geometric editing.

\noindent\textbf{Global Shape Alignment (Variant G).}
Omitting Global Shape Alignment in variant G and feeding the generated prior in
its native coordinate frame yields the most severe degradation, pushing CD to
9.52, EMD to 12.65, and DCD to 0.91. Local geometric operators cannot
compensate for large initial pose and scale misalignments, confirming that
image-bridged global alignment is a necessary foundation for subsequent
refinement.

\begin{table}[t]
    \centering
    \caption{Effect of different refinement MLLM backbones on
    Redwood~\cite{redwood}. CD and EMD are scaled by $10^2$, DCD is unscaled,
    and Tokens reports average refinement tokens per case (in millions).}
    \label{tab:mllm_ablation_redwood}
    \small
    \setlength{\tabcolsep}{3pt}
    \begin{tabular}{@{}lrrrr@{}}
        \toprule
        MLLM & CD $\downarrow$ & EMD $\downarrow$ & DCD $\downarrow$ & Tokens (M/case) \\
        \midrule
        GPT-6 Astra & \textbf{1.50} & \textbf{2.40} & \textbf{0.54} & 0.644 \\
        DeepSeek V4.1 Flash & 1.51 & 2.43 & 0.55 & 0.207 \\
        GLM 5.3 Flash & 1.53 & 2.46 & 0.55 & 0.129 \\
        \bottomrule
    \end{tabular}
\end{table}

\noindent\textbf{Refinement MLLM Backbone.}
Table~\ref{tab:mllm_ablation_redwood} compares three frontier MLLMs as the
refinement reasoning core under identical priors, views, and geometric tools.
GPT-6 Astra delivers the lowest geometric error across all metrics, while
DeepSeek V4.1 Flash and GLM 5.3 Flash achieve nearly identical accuracy, with
CD increasing by only 0.01 and 0.03, respectively. Meanwhile, these two
lighter backbones reduce token consumption by $3.1\times$ and $5.0\times$
relative to GPT-6 Astra, dropping from 0.644M to 0.207M and 0.129M tokens per
case. These results show that ComAgent3D's effectiveness stems from its
structured agentic workflow rather than dependence on a single heavy model,
offering a favorable accuracy--efficiency trade-off across MLLM backbones.

\label{sec:conc}
\section{Conclusion}
We presented ComAgent3D, a closed-loop agentic framework for zero-shot point
cloud completion in the wild. By placing an MLLM at the reasoning core,
ComAgent3D interprets partial observations, directs generative and geometric
tools, and verifies intermediate updates through visual feedback. Combining the
Prior Mining Agent, Global Shape Alignment, and the Geometric Refinement Agent,
our system recovers complete, observation-consistent geometry across indoor
RGB-D scans, sparse outdoor LiDAR returns, and open-vocabulary 3D assets, while
transferring effectively across different MLLM backbones. Moreover, the same
framework naturally extends to single-image 3D scene reconstruction,
generalizing robustly to diverse and cluttered real-world scenes. More broadly, our results suggest a path beyond fixed completion pipelines
toward an agentic paradigm for 3D vision, where multimodal reasoning actively
turns partial observations into faithful open-world geometry.

\noindent\textbf{Limitations and Future Work.}
Despite its strong generalization and geometric fidelity, ComAgent3D incurs
higher inference cost than single-pass networks due to iterative MLLM
reasoning, generative tool calls, and visual verification. Currently, the
system invokes the same reasoning backbone for every decision and solves each
object independently from scratch. We see two promising directions for reducing
this cost. First, motivated by our finding that lighter MLLMs maintain accuracy
with far fewer tokens, adaptive routing could dynamically allocate model
capacity, delegating routine surface updates and checks to lightweight models
while reserving heavier reasoning for complex part-level edits. Second,
introducing experience reuse across similar objects or repeated instances
within a scene could transfer verified prompts, viewpoints, and correction
strategies as starting points for new observations, reducing redundant
reasoning while enabling the agent to improve over time.

\renewcommand{\IEEEbibitemsep}{-0.35pt plus 0.5pt}
\bibliographystyle{IEEEtran}
\bibliography{main}

\end{document}